\documentclass[10pt,journal,compsoc]{IEEEtran}
\usepackage{amsmath,amsfonts}
\usepackage{algorithmic}
\usepackage{algorithm}
\usepackage{array}
\usepackage[caption=false,font=normalsize,labelfont=sf,textfont=sf]{subfig}
\usepackage{multirow} % for \multirow in tables
\usepackage{booktabs} % for \toprule, \midrule, \cmidrule, \bottomrule
\usepackage{graphicx}
\usepackage[table]{xcolor}
\usepackage{pifont}
\newcommand{\cmark}{\ding{51}} 
\newcommand{\xmark}{\ding{55}}  
\usepackage{textcomp}
\usepackage{stfloats}
\usepackage{url}
\usepackage{verbatim}
\usepackage{amssymb}
\usepackage{tabularx}
\usepackage{makecell}
\ifCLASSOPTIONcompsoc
  \usepackage[nocompress]{cite}
\else
  \usepackage{cite}
\fi
\usepackage[breaklinks=true,colorlinks,citecolor=blue,linkcolor=red,urlcolor=blue]{hyperref}
\definecolor{degenColor}{RGB}{0, 121, 121}    % 深青色，hex #007979
\definecolor{dynamColor}{RGB}{46, 125, 50}    % 深绿色，hex #2E7D32
\definecolor{compColor}{RGB}{191, 87, 0}      % 深橙色，hex #BF5700

\def\affilHIT{Weiyu Zhao, Sizhe Zhao, Qinglin Liu, Chenyang Wang, and Shengping Zhang are with the School of Computer Science and Technology, Harbin Institute of Technology, Weihai 264209, China. (Corresponding author: Shengping Zhang.)}
\def\affilNTU{Haozhe Xie is with S-Lab, Nanyang Technological University, Singapore 637335.}
\def\affilHITSZ{Shuo Yang is with the School of Computer Science and Technology, Harbin Institute of Technology, Shenzhen 518055, China.}
\def\affilSDU{Huan Wang is with the School of Control Science and Engineering, Shandong University, Jinan 250002, China.}
\def\affilRaytron{Shuigen Wang is with Raytron Technology Co., Ltd., Yantai 265501, China.}
\def\affilTHU{Xiangyang Ji is with the Department of Automation, Tsinghua University, Beijing 100190, China.}

\begin{document}
\title{MiDiVLA: Pretraining Vision-Language-Action Models with Multi-Scale Decoupled Latent Actions from Internet Videos}
\author{
Weiyu Zhao, Haozhe Xie, Shuo Yang, Sizhe Zhao, Huan Wang, Shuigen Wang, Qinglin Liu, \\ Chenyang Wang,
Shengping Zhang and Xiangyang Ji \\[4pt]
{\normalsize Project Page: \url{https://weiyu0726.github.io/midivla/}}
\ifCLASSOPTIONcompsoc
  \IEEEcompsocitemizethanks{%
    \IEEEcompsocthanksitem \affilHIT%
    \IEEEcompsocthanksitem \affilNTU%
    \IEEEcompsocthanksitem \affilHITSZ%
    \IEEEcompsocthanksitem \affilSDU%
    \IEEEcompsocthanksitem \affilRaytron%
    \IEEEcompsocthanksitem \affilTHU%
  }
\else
  \thanks{\affilHIT}%
  \thanks{\affilNTU}%
  \thanks{\affilHITSZ}%
  \thanks{\affilSDU}%
  \thanks{\affilRaytron}%
  \thanks{\affilTHU}%
\fi
}
% The paper headers
% \markboth{IEEE Transactions on Pattern Analysis and Machine Intelligence}%
% {Zhao \MakeLowercase{\textit{et al.}}: Pretraining Vision-Language-Action Models with Multi-Scale Decoupled Latent Actions}

% For compsoc journals (e.g., TPAMI), the abstract and index terms are part of
% the title block and must be declared BEFORE \maketitle. In non-compsoc mode,
% \maketitle ignores this and \IEEEdisplaynontitleabstractindextext prints
% them at the usual position instead.
\IEEEtitleabstractindextext{%

\begin{abstract}
Vision-language-action (VLA) models are promising for general-purpose robotic manipulation, but their reliance on large-scale teleoperated trajectories limits scalability. We propose \textbf{MiDiVLA}, a framework for learning latent actions from unlabeled Internet videos through multi-scale decoupled dynamics modeling. The framework is motivated by two empirical observations: (1) action information is distributed across multiple quantization scales rather than confined to any individual scale, and (2) scale-specific constraints can reshape this distribution, and the coarsest scale is the only placement with no upstream path for action leakage, which yields the clearest localization.
MiDiVLA therefore applies a degeneration constraint to concentrate temporally critical dynamics at the coarsest scale, where compression suppresses appearance-specific information while preserving action-relevant transitions. A temporal composition branch further promotes reusable transition dynamics over frame-specific artifacts. The resulting latent actions provide pseudo-labels for VLA pretraining on Internet videos, followed by adaptation with limited robot data. We evaluate MiDiVLA on LARY, SimplerEnv, and four real-world Franka manipulation tasks. MiDiVLA achieves competitive average representation quality on LARY, with particular strength on robot-centric splits. With EgoDex pretraining, it improves average success from 52.1\% to 64.6\% in SimplerEnv and from 38.7\% to 61.7\% on the Franka tasks.

\end{abstract}

}

\maketitle

\IEEEdisplaynontitleabstractindextext
\IEEEpeerreviewmaketitle

\ifCLASSOPTIONcompsoc
\IEEEraisesectionheading{\section{Introduction}\label{sec:introduction}}
\else
\section{Introduction}\label{sec:introduction}
\fi

\IEEEPARstart{V}{ision}-language-action (VLA) models have emerged as a promising paradigm for general-purpose robotic manipulation, transferring strong visual and linguistic priors to policy learning~\cite{kim2024openvla, black2024pi_0,pertsch2025fast,yang2025instructvla,wang2025vla}. 
Despite this progress, current VLA models still depend heavily on teleoperated robot trajectories collected from real systems~\cite{walke2023bridgedata,o2024open,bu2025agibot,wu2026pragmatic}.
Such data are expensive to acquire, tightly coupled to specific embodiments, and limited in behavioral diversity. 
Recent studies suggest that learning \emph{latent actions} directly from videos is feasible~\cite{bruce2024genie,ye2024latent,bardes2024v,bu2025univla,liang2025clam,chen2024moto,routray2025vipra}. These methods typically infer action tokens through inverse dynamics, future-frame prediction, or related video reconstruction objectives, and subsequently use them as supervision for VLA pretraining. 
However, pixel-level reconstruction does not distinguish action-induced state changes from their visual manifestations. 
In Internet videos, viewpoint changes, background clutter, object texture, illumination, and human appearance frequently co-vary with motion, allowing latent tokens to minimize reconstruction error by encoding appearance shortcuts rather than transferable transition dynamics. Some methods mitigate this problem using external motion signals, such as hand keypoints~\cite{yang2025egovla}, optical flow~\cite{zhong2025flowvla}, or proprioceptive robot states and actions~\cite{chen2025villa}, but consequently depend on external motion estimators or labeled robot trajectories.
The central challenge is therefore to isolate transferable transition dynamics from high-dimensional appearance variation without relying on external motion supervision.

Multi-scale residual quantization provides a promising structural prior for this separation. Coarse scales have limited representational capacity, whereas finer scales progressively encode residual details. This hierarchy creates the possibility of assigning compact transition information to a coarse scale while leaving appearance and spatial details to finer scales. However, a standard reconstruction objective provides no explicit rule governing where action information should reside. This raises two questions: how is action information naturally organized across scales, and can its allocation be controlled?

To answer these questions, we analyze the cross-scale organization of action information in a multi-scale quantized dynamics model and identify two empirical observations. First, \emph{sensitivity without exclusivity}: the predicted transition exhibits the strongest sensitivity to perturbations at the middle scale, while perturbing other scales also affects the prediction, indicating that this sensitivity is not exclusive. 
Second, \emph{bottleneck placement reshapes action allocation}: scale-specific bottleneck constraints alter the observed cross-scale sensitivity patterns, suggesting a reorganization of action-related information. When the constraint is applied at a finer scale, perturbing preceding coarser scales still substantially affects the predicted transition. 
Empirically, the clearest localization is observed at the coarsest scale.

\begin{figure*}[t]
    \centering
    \includegraphics[width=1\linewidth]{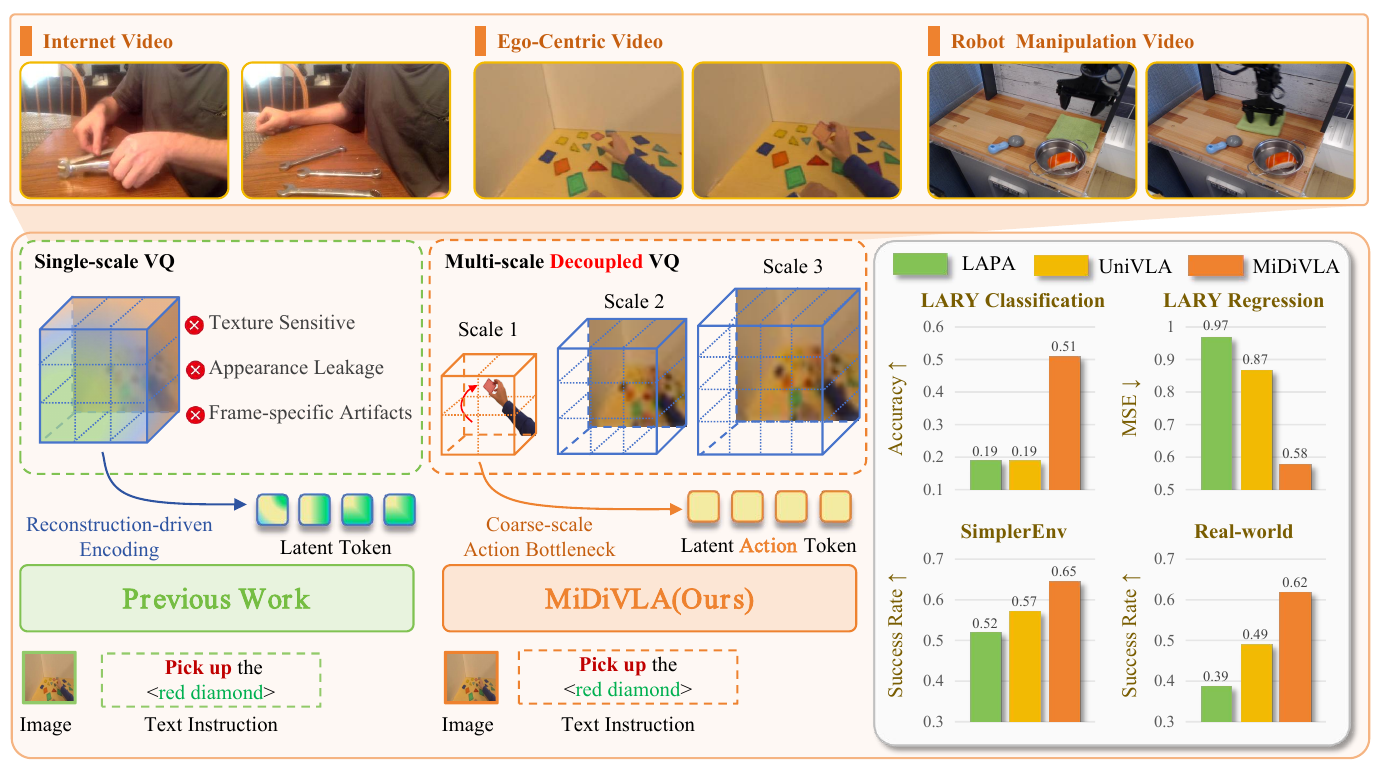}
\caption{\textbf{Comparison between MiDiVLA and previous work.}
Internet videos provide abundant transition examples, but single-scale latent-action pretraining tends to entangle action with appearance. MiDiVLA instead learns multi-scale decoupled representations, using the coarsest tokens as compact latent action supervision while retaining appearance and context at finer scales. MiDiVLA achieves consistent improvements across LARY, SimplerEnv, and real-world manipulation evaluations.
 }
    \label{fig:teaser}
\end{figure*}

These findings motivate \textbf{MiDiVLA}, a degeneration-guided framework that places the action bottleneck at the first scale. This scale is structurally unique because it has no preceding bypass path and provides the strongest compression in the hierarchy. The degeneration constraint encourages transition-critical information to concentrate within this bottleneck, while finer scales retain residual appearance and contextual details. To further encourage the bottleneck to capture reusable dynamics rather than frame-specific differences, we introduce a temporal composition branch that requires adjacent transition codes to compose into valid multi-step transitions.

Building upon the resulting latent action space, we pretrain a VLA model to predict action tokens from visual observations and language instructions, and subsequently adapt it to real robot control using a small amount of robot data. Internet-video pretraining thereby contributes not only semantic diversity but also a structurally cleaner supervisory signal, in which action and appearance are factorized by design rather than left entangled by the training objective.
In summary, this paper makes the following contributions:
\begin{itemize}
\item We identify two empirical cross-scale findings in multi-scale quantized dynamics, \emph{sensitivity without exclusivity} and \emph{bottleneck placement reshapes action allocation}, which motivate the design of MiDiVLA.
\item We propose MiDiVLA, a degeneration-guided framework built around a first-scale action bottleneck that applies the strongest compression to transition-critical information while deferring appearance and contextual details to finer scales.
\item We introduce a temporal composition branch that regularizes the bottleneck to be compositional across adjacent transitions, capturing reusable dynamics rather than frame-local artifacts.
\item We demonstrate that the learned latent actions provide effective VLA pretraining supervision, yielding consistent improvements over prior latent-action methods on LARY~\cite{nie2026lary}, SimplerEnv~\cite{li2024evaluating}, and real-world manipulation tasks.
\end{itemize}

\section{Related Work}
\label{sec:related}

\subsection{Vision-Language-Action Models}
\label{sec:rw_vla}

Embodied intelligence aims to develop agents that can perceive, reason, and act in physical environments. Rapid progress has been achieved across a wide range of domains, including vision-language navigation~\cite{xu2026dream,wang2023learning,zhang2025hoz++,gao2023room}, embodied question answering~\cite{das2018embodied,tan2023knowledge}, and robotic manipulation~\cite{zhao2023learning, jang2022bc}. VLA models extend pretrained vision-language models to robot control~\cite{pertsch2025fast,zhao2026tapsampling,intelligence2025pi_,kim2024openvla,zitkovich2023rt,jiang2025galaxea,luo2025being,zhao2025cot,wang2025vla,gao2025vla}. Existing action decoders cover a broad spectrum of representations, including discrete tokenization based on language vocabularies~\cite{zitkovich2023rt,kim2024openvla}, diffusion- and flow-matching-based policies~\cite{black2024pi_0,intelligence2025pi_,team2024octo}, and spatial action representations~\cite{zhen20243d,qu2025spatialvla}. Despite substantial architectural diversity, these methods rely on teleoperated robot trajectories~\cite{walke2023bridgedata,o2024open,bu2025agibot}, which are costly to collect, tightly coupled to specific embodiments, and limited in behavioral diversity. Even Open X-Embodiment~\cite{o2024open}, the largest effort to aggregate robot data, remains several orders of magnitude smaller than the datasets used to train modern VLMs. This gap has motivated increasing interest in extracting action supervision from Internet video.

\subsection{Action Supervision from Internet Video}
\label{sec:rw_video_action}

Learning transferable representations from unlabeled video has been extensively studied in self-supervised video representation learning. Reconstruction-based methods, such as VideoMAE~\cite{tong2022videomae}, learn temporal representations through masked video reconstruction. Predictive approaches, including CPC~\cite{oord2018representation}, CDNA~\cite{finn2016unsupervised}, and latent predictive models such as V-JEPA~\cite{bardes2024v}, encourage representations that capture temporal dynamics across video frames. These studies demonstrate that temporal prediction provides a scalable source of supervision for learning motion-aware and dynamics-aware representations from large-scale video corpora. Recent robot learning methods~\cite{ma2022vip,nair2022r3m,kareer2025egomimic} further extend this paradigm to human manipulation videos by treating temporal variation as an implicit form of action supervision.

Building upon this paradigm, recent VLA and robot learning approaches derive latent action representations through inverse dynamics modeling (IDM) or forward prediction objectives. Genie~\cite{bruce2024genie} first demonstrates that a discrete latent action space can be recovered from unlabeled Internet videos at scale, enabling action-controllable generation. LAPA~\cite{ye2024latent} trains a VQ-based IDM on human videos to extract discrete action tokens for VLA pretraining. UniVLA~\cite{bu2025univla} incorporates language conditioning into the IDM to better disentangle task-relevant motion. Moto~\cite{chen2024moto} and GR00T~\cite{bjorck2025gr00t} combine future-frame prediction with codebook quantization, whereas CoMo~\cite{yang2025learning} and CLAM~\cite{liang2025clam} operate in continuous latent spaces. Nevertheless, all of these methods derive supervision exclusively from temporal prediction and depend on emergent disentanglement, without explicitly constraining the allocation of motion and appearance information within the latent hierarchy.

A fundamental limitation of reconstruction-based objectives is appearance leakage, where background texture, viewpoint changes, illumination variation, and scene identity are encoded together with motion cues in the action representation~\cite{liang2025clam,hu2024video}. Because Internet videos exhibit uncontrolled variation across multiple visual factors, pixel-level reconstruction losses treat all correlated changes as equally valid explanations for temporal differences. Although language conditioning in UniVLA~\cite{bu2025univla} and contrastive objectives in CLAM~\cite{liang2025clam} partially mitigate this issue, neither method explicitly guarantees the separation of motion and appearance within the latent hierarchy. Another research direction introduces external motion signals, such as hand keypoints~\cite{yang2025egovla,zheng2026egoscale,kareer2025emergence}, optical flow~\cite{zhong2025flowvla,xu2025flow}, and auxiliary motion-extraction pipelines~\cite{baker2022video,zhou2025mitigating}. While these methods reduce appearance interference, they rely on external estimators that may be unreliable under occlusion or domain shift and often impose predefined motion abstractions that are not well aligned with manipulation-relevant transitions.

MiDiVLA addresses appearance leakage without relying on external estimators by introducing a structural constraint. Specifically, the degeneration-guided bottleneck enforces the separation of action and appearance information across distinct latent scales. Compared with IDM-based approaches, MiDiVLA provides an explicit mechanism for controlling the localization of action information rather than depending on emergent latent organization. Compared with estimator-based approaches, it achieves appearance-robust action encoding using only the training objective.

\section{Empirical Analysis}
\label{sec:Findings}

The core challenge in learning latent actions from Internet videos is to separate action-induced state changes from appearance and obtain a clean action representation.
As shown in Figure~\ref{fig:teaser}, existing methods~\cite{ye2024latent,chen2025villa} learn latent tokens at a single scale and thus entangle action information with appearance.
Multi-scale quantization offers a way to separate transition dynamics from visual details by encoding them at different scales.
However, using multi-scale tokens under the same reconstruction objective does not enforce this separation.
Action information can still spread across scales and remain entangled with appearance.
We therefore propose a question: \textbf{\emph{Where does latent action reside?}} To answer the question, we analyze how action information is distributed across scales and how scale-specific constraints change this distribution, from which we identify two empirical observations: \textbf{\emph{sensitivity without exclusivity}} and \textbf{\emph{bottleneck placement reshapes action allocation}}.

\begin{figure}[t]
    \centering
    \includegraphics[width=1\linewidth]{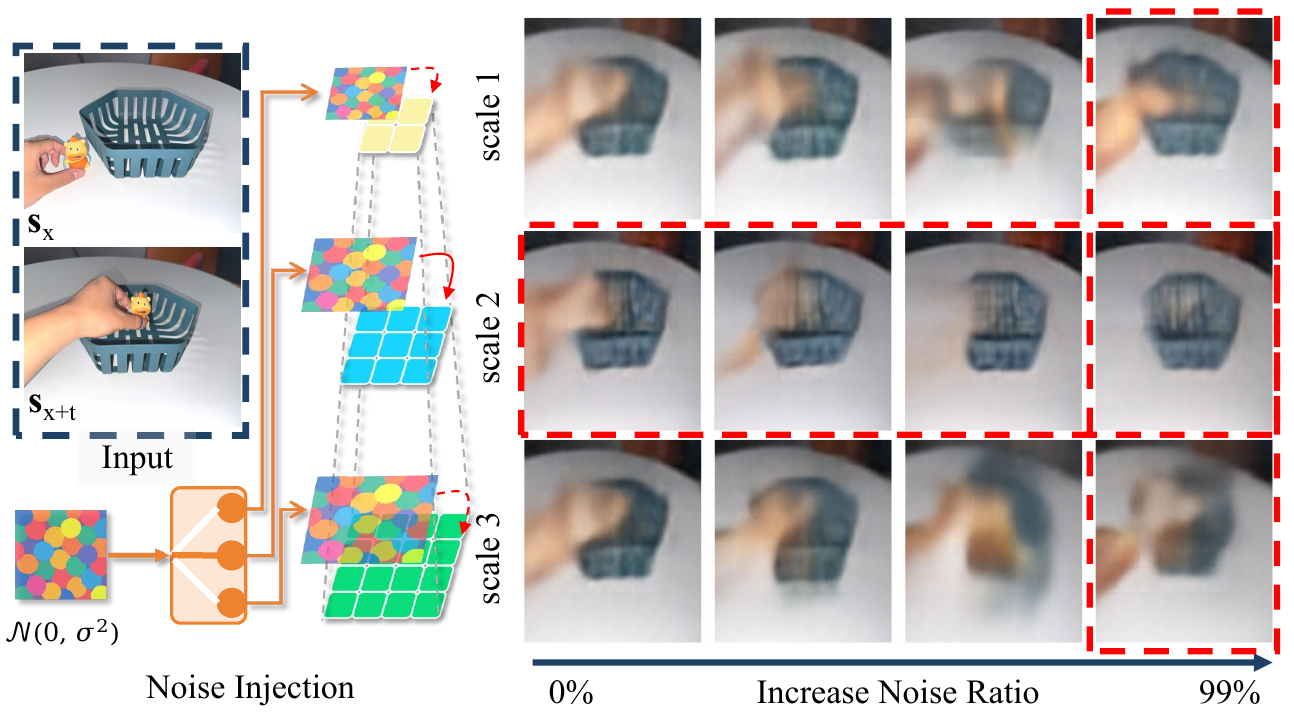}
    \caption{\textbf{Pixel-level visualization of the disruption experiment.}
    Gaussian noise is injected into the pre-quantized feature of one scale at a time while the others are kept intact, with the noise ratio increasing from $0\%$ to $99\%$ (columns). Corrupting the middle scale progressively erases the manipulation motion and the prediction regresses toward $\mathbf{S}_{x}$, whereas corrupting the high (finest) or low (coarsest) scale primarily affects texture or coarse structure, respectively.}
    \label{fig:pixel_disruption}
\end{figure}

\begin{figure*}[t]
    \centering
    \includegraphics[width=1\linewidth]{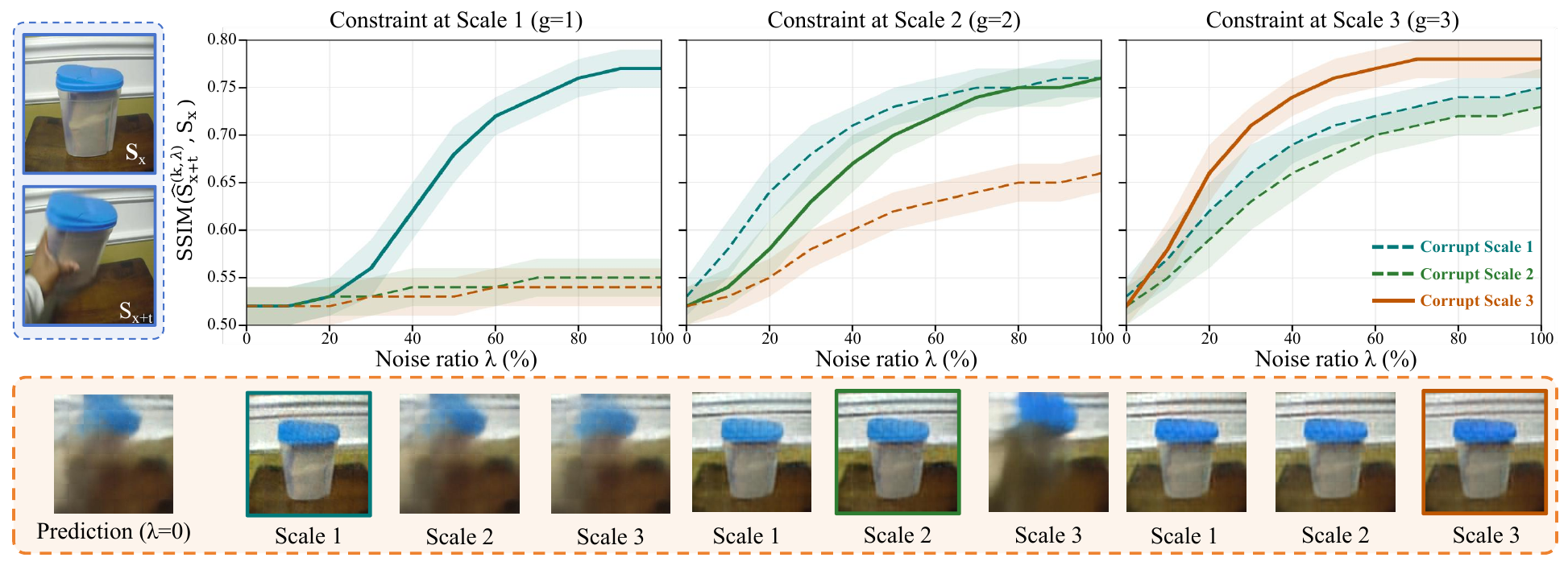}
\caption{\textbf{Bottleneck placement reshapes action allocation across scales.}
Each panel corresponds to a model trained with the degeneration constraint at scale $g\in\{1,2,3\}$.
Curves report the SSIM between the perturbed prediction and $\mathbf{S}_{x}$ as the noise ratio $\lambda$ increases when corrupting scale $k$; higher values indicate stronger regression toward $\mathbf{S}_{x}$ and thus greater transition sensitivity to that scale.
The sensitivity $\tilde{\mathcal{A}}_{x,t}^{k\mid g}$ averages each curve over the noise schedule.
Solid curves denote the trained constraint ($k=g$), dashed curves the off-diagonal responses, and shaded bands $\pm 1$ std over evaluation clips.
The bottom strip shows the pixel-level counterpart: the unperturbed prediction ($\lambda=0$), followed by three groups for $g=1,2,3$, each corrupting $k=1,2,3$ in turn.
Colored borders mark the diagonal cases, where the prediction collapses back to $\mathbf{S}_{x}$.}
    \label{fig:scale_noise}
\end{figure*}

\subsection{Analysis Setup and Disruption Protocol}
From each video, we sample a pair of frames $(\mathbf{S}_{x},\mathbf{S}_{x+t})$ with starting time $x$ and temporal interval $t$.
The two frames are regarded as two states of a dynamical system, which aims to model the transition from $\mathbf{S}_{x}$ to $\mathbf{S}_{x+t}$.
We consider a multi-scale VQ dynamics model with $n$ quantization scales, which comprises an inverse dynamics encoder (IDM) $\mathrm{I}(\mathbf{L}_{x,t} \mid \mathbf{S}_{x},\mathbf{S}_{x+t})$ and a forward dynamics decoder (FDM) $\mathrm{F}_{\boldsymbol{\theta}}(\mathbf{S}_{x};\mathbf{L}_{x,t})$, where $\mathbf{L}_{x,t}$ denotes the multi-scale latent tokens of the state transition.
The encoder maps the two observations to a continuous transition feature $\mathbf{f}\in\mathbb{R}^{C\times H\times W}$, where $C$, $H$, and $W$ denote its channel, height, and width dimensions, and then quantizes $\mathbf{f}$ in a coarse-to-fine manner into multi-scale latent tokens $\mathbf{L}_{x,t}=\{\mathbf{r}_{x,t}^{(1)},\mathbf{r}_{x,t}^{(2)},\ldots,\mathbf{r}_{x,t}^{(n)}\}$, where $\mathbf{r}_{x,t}^{(k)}$ denotes the quantized latent embedding at scale $k$.
The decoder then reconstructs the future frame from the initial frame and this latent hierarchy, i.e., $\hat{\mathbf{S}}_{x+t}=\mathrm{F}_{\boldsymbol{\theta}}(\mathbf{S}_{x};\mathbf{L}_{x,t})$, so that $\mathbf{L}_{x,t}$ is the only channel through which transition information reaches the prediction.
The concrete quantization procedure is deferred to Section~\ref{sec:multi}; the analysis below only requires that the tokens are produced scale by scale.
Under standard forward dynamics reconstruction training, the model distributes different types of information across scales without explicit control.
Let $\mathbf{f}_{x,t}^{(k)}$ denote the pre-quantized feature map at scale $k$, namely the feature entering the $k$-th quantization stage before codebook lookup, whose quantized counterpart is $\mathbf{r}_{x,t}^{(k)}$.
For each scale $k\in\{1,\ldots,n\}$, we corrupt $\mathbf{f}_{x,t}^{(k)}$ while keeping the remaining scales unchanged:
\begin{equation}
\tilde{\mathbf{f}}_{x,t}^{(k)}
=
(1-\lambda)\mathbf{f}_{x,t}^{(k)}
+
\lambda\boldsymbol{\epsilon},
\qquad
\boldsymbol{\epsilon}
\sim
\mathcal{N}(\mathbf{0},\sigma_{k}^2\mathbf{I}),
\label{eq:perturbation}
\end{equation}
where $\sigma_{k}^2$ matches the empirical variance of $\mathbf{f}_{x,t}^{(k)}$ and $\lambda\in[0,1]$ controls the corruption strength.
Applying the perturbation before vector quantization provides a continuous control parameter for the corruption strength and avoids the discontinuities caused by directly modifying discrete token indices.
Quantizing $\tilde{\mathbf{f}}_{x,t}^{(k)}$ in place of $\mathbf{f}_{x,t}^{(k)}$ yields a corrupted latent set $\tilde{\mathbf{L}}_{x,t}^{(k,\lambda)}$ that differs from $\mathbf{L}_{x,t}$ only at scale $k$.
Let $\hat{\mathbf{S}}_{x+t}^{(k,\lambda)}=\mathrm{F}_{\boldsymbol{\theta}}(\mathbf{S}_{x};\tilde{\mathbf{L}}_{x,t}^{(k,\lambda)})$ denote the corresponding prediction.
We use $\mathrm{SSIM}$ to quantify the extent to which the prediction regresses toward $\mathbf{S}_{x}$.
We define the action sensitivity of scale $k$ as
\begin{equation}
\mathcal{A}_{x,t}^{k}
=
\frac{1}{|\Lambda|}
\sum_{\lambda\in\Lambda}
\mathrm{SSIM}
\left(
\hat{\mathbf{S}}_{x+t}^{(k,\lambda)},
\mathbf{S}_{x}
\right),
\label{eq:scale_sensitivity}
\end{equation}
where $\Lambda$ denotes the set of evaluated noise ratios.
A larger $\mathcal{A}_{x,t}^{k}$ indicates that the perturbed prediction is structurally closer to $\mathbf{S}_{x}$.
This means that perturbing scale $k$ removes more transition information and that the predicted transition depends more strongly on this scale.
The same protocol also applies to a model trained with the degeneration constraint at scale $g$ (Section~\ref{sec:degradation}), whose decoder is denoted by $\mathrm{F}_{\boldsymbol{\theta}}^{(g)}$.
We write $\tilde{\mathcal{A}}_{x,t}^{k\mid g}$ for the sensitivity obtained by perturbing scale $k$ in that model,
\begin{equation}
\tilde{\mathcal{A}}_{x,t}^{k\mid g}
=
\frac{1}{|\Lambda|}
\sum_{\lambda\in\Lambda}
\mathrm{SSIM}
\left(
\mathrm{F}_{\boldsymbol{\theta}}^{(g)}
\bigl(\mathbf{S}_{x};\tilde{\mathbf{L}}_{x,t}^{(k,\lambda)}\bigr),
\mathbf{S}_{x}
\right),
\label{eq:scale_sensitivity_constrained}
\end{equation}
where $\tilde{\mathbf{L}}_{x,t}^{(k,\lambda)}$ is produced by the encoder of the same constrained model.

\subsection{Finding 1: Sensitivity without Exclusivity}

For the baseline model trained without any degeneration constraint, we first analyze how action information is organized across the multi-scale representation under the standard dynamics reconstruction objective. 
As shown in Figure~\ref{fig:pixel_disruption}, corrupting the middle scale produces the strongest visual regression toward $\mathbf{S}_{x}$ and removes the most salient action cues.
This indicates that, under the dynamics reconstruction objective, future-state prediction is most sensitive to perturbations of the middle-scale representation.

However, sensitivity at a particular scale does not necessarily imply that action information is exclusively localized there. 
Since the dynamics reconstruction objective is driven by pixel-level reconstruction of future observations, rather than an explicit objective for isolating action-related factors, it provides no direct incentive to disentangle action dynamics from appearance-related cues. 
Perturbing scales other than the middle scale also induces a visible shift toward $\mathbf{S}_{x}$, suggesting that action-related information extends beyond the most sensitive scale and is distributed across the multi-scale dynamics representation.
Consequently, the dynamics reconstruction objective alone may be insufficient to learn disentangled action representations, motivating an additional mechanism for explicit regulation of the cross-scale organization of action information.

\begin{figure*}[t]
    \centering
    \includegraphics[width=1\linewidth]{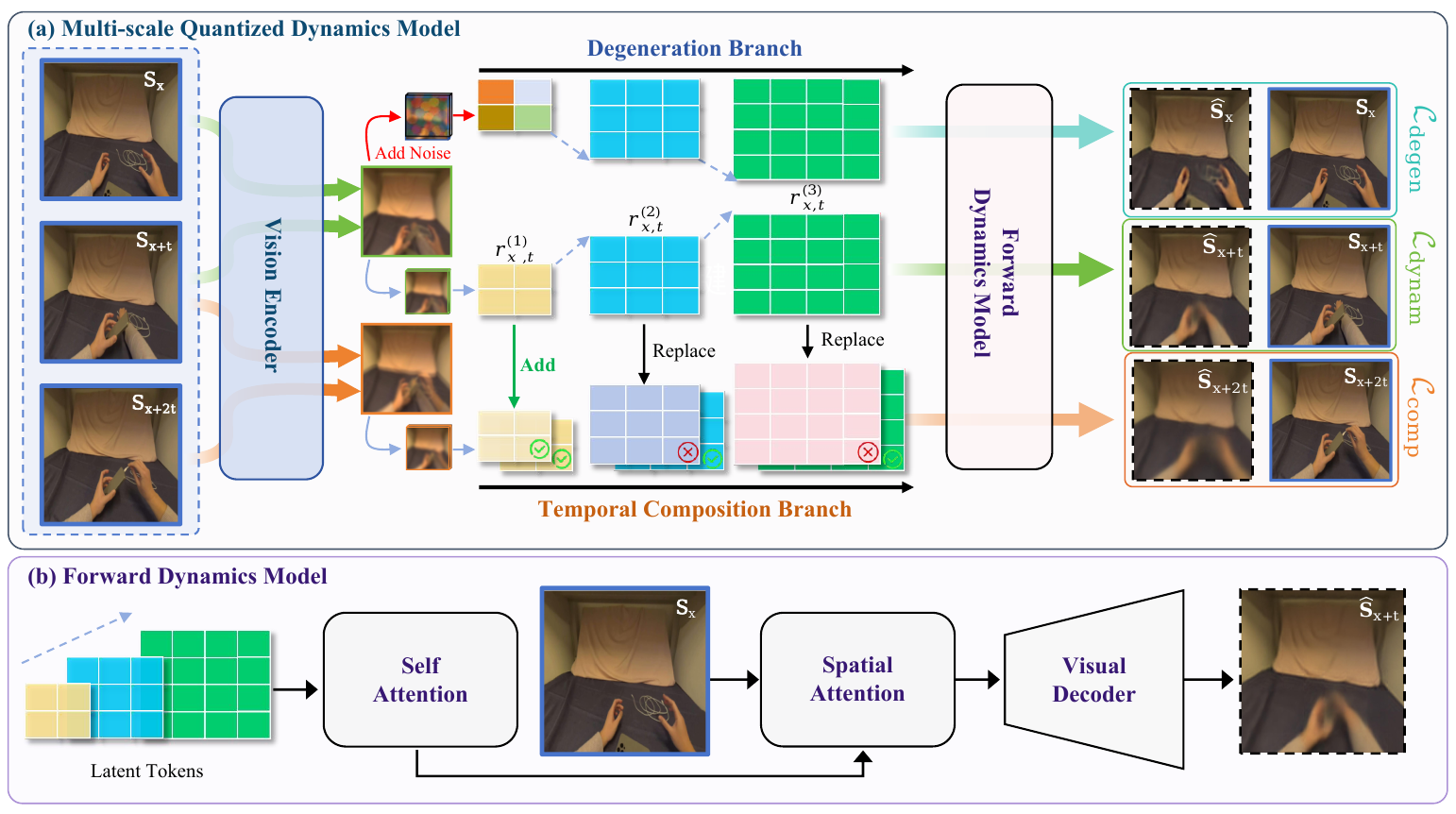}
\caption{\textbf{Degeneration-based multi-scale dynamics framework.}
(a) \textit{Multi-scale quantized dynamics model.} The encoder $\mathrm{I}$ quantizes the transition $\mathbf{S}_{x}\!\to\!\mathbf{S}_{x+t}$ into multi-scale tokens $\mathbf{L}_{x,t}$, and a shared decoder $\mathrm{F}_{\boldsymbol{\theta}}$ runs in three branches: the \textbf{\textcolor{dynamColor}{main branch}} reconstructs $\mathbf{S}_{x+t}$ ($\mathcal{L}_{\mathrm{dynam}}$); the \textbf{\textcolor{degenColor}{degeneration branch}} corrupts the first scale and regresses toward $\mathbf{S}_{x}$ ($\mathcal{L}_{\mathrm{degen}}$), establishing the action bottleneck $\mathbf{a}_{x,t}\triangleq\mathbf{r}_{x,t}^{(1)}$; the \textbf{\textcolor{compColor}{temporal composition branch}} composes adjacent first-scale tokens to predict $\mathbf{S}_{x+2t}$ ($\mathcal{L}_{\mathrm{comp}}$).
(b) \textit{Forward dynamics model.} Latent tokens pass through self-attention, $\mathbf{S}_{x}$ enters via spatial attention, and a visual decoder produces $\hat{\mathbf{S}}_{x+t}$.}
    \label{fig:pipeline}
\end{figure*}

\subsection{Finding 2: Bottleneck Placement Reshapes Action Allocation}

To examine whether the degeneration constraint can concentrate action information at a designated scale, we train three models with the constraint imposed during training at Scale~1, Scale~2, and Scale~3, respectively, and repeat the scale-disruption analysis. The results are summarized in Figure~\ref{fig:scale_noise}, which reports $\tilde{\mathcal{A}}_{x,t}^{k\mid g}$ for $k,g\in\{1,2,3\}$.

By construction, the constraint at scale $g$ optimizes the model to regress toward $\mathbf{S}_{x}$ when that scale is corrupted. The diagonal responses ($k=g$) are therefore directly shaped by the training objective and, by themselves, do not demonstrate exclusive localization. Instead, the off-diagonal responses indicate whether the prediction remains sensitive to perturbations at other scales.  

When $g=1$, corrupting the finer scales ($k>1$) produces only small $\tilde{\mathcal{A}}_{x,t}^{k\mid g}$, suggesting a stronger concentration of action-related transition
information at Scale~1. In contrast, when $g\in\{2,3\}$, corrupting the preceding coarser scales ($k<g$) still produces large $\tilde{\mathcal{A}}_{x,t}^{k\mid g}$, indicating that these upstream scales retain transition information. 
Thus, the degeneration constraint reshapes the observed cross-scale sensitivity pattern. 
Among the tested placements, the clearest evidence of localization is observed when the constraint is applied at the coarsest scale.

\subsection{Our Insight}

Findings 1 and 2 suggest a design principle: an effective action bottleneck should not only make the predicted transition depend on the constrained scale, but also avoid leaving any preceding path through which action information can bypass the bottleneck. This requirement follows from the sequential coarse-to-fine structure of residual quantization, illustrated in the multi-scale quantization stage of Figure~\ref{fig:pipeline}(a).
Scale~1 first encodes the encoder feature, while each finer scale quantizes only the residual left by the preceding scales. A constraint at scale $g$ can suppress redundant action cues in subsequent finer scales, but it does not directly prevent preceding scales ($k<g$) from retaining transition information. This explains the upstream residual responses observed when $g>1$.

Scale~1 is structurally distinct because it has the lowest spatial resolution and no preceding scale. Placing the constraint at Scale~1 therefore closes the upstream path for action information while positioning all remaining scales downstream of the bottleneck. Accordingly, we use the first and coarsest scale as the action bottleneck, encouraging subsequent scales to encode residual state and appearance details. This allocation provides a structural basis for separating transferable transition dynamics from domain-specific appearance variations. The token-selection ablation in Section~\ref{sec:ablation} further supports the use of first-scale bottleneck tokens as VLA supervision.

\section{Our Approach}

\subsection{Multi-Scale Quantized Dynamics Model}
\label{sec:multi}

To learn action representations across multiple spatial and temporal scales while reducing pixel-level redundancy in web videos, we employ a multi-scale VQ-VAE that implicitly disentangles motion dynamics from visual appearance. The overall architecture is shown in Figure~\ref{fig:pipeline}. We follow the sampling protocol and the IDM and FDM formulation of Section~\ref{sec:Findings}, and specify below how the transition feature $\mathbf{f}$ is quantized into the latent hierarchy $\mathbf{L}_{x,t}$.

The transition feature $\mathbf{f}$ is discretized by Multi-Scale Residual Quantization (MSRQ), summarized in Algorithm~\ref{alg:msrq}. A single codebook $\mathbf{Z} \in \mathbb{R}^{V \times D}$, where $V$ and $D$ denote the number and the dimension of the code vectors, is shared across all scales, and residual connections between quantization stages follow the design of~\cite{tian2024visual}. Specifically, $\mathbf{f}$ is decomposed in a coarse-to-fine manner: at each scale $k \in \{1,\ldots,n\}$, the residual left by the preceding scales is downsampled to resolution $p_{k}$ (with $p_{n} = H$), yielding the pre-quantized feature $\mathbf{f}_{x,t}^{(k)}$ analyzed in Section~\ref{sec:Findings}, which is quantized by the nearest-neighbor codebook lookup $\mathrm{Q}_{\mathbf{Z}}(\cdot)$, upsampled back to $H \times W$, and refined by a convolution $\varphi_{k}$ that compensates for upsampling information loss. The refined feature is accumulated into a reconstruction estimate, whereas the remaining residual error is propagated to the next finer scale. This procedure produces the latent hierarchy $\mathbf{L}_{x,t}$, whose $k$-th element $\mathbf{r}_{x,t}^{(k)}$ is the refined quantized embedding at scale $k$. After quantization, a straight-through estimator bridges the accumulated reconstruction and the original feature $\mathbf{f}$.
The forward dynamics decoder, equipped with spatiotemporal attention, then predicts the future observation from $\mathbf{S}_{x}$ and $\mathbf{L}_{x,t}$. Expanding $\mathbf{L}_{x,t}$ into its scale-wise components, the prediction reads
\begin{equation}
\hat{\mathbf{S}}_{x+t} = \mathrm{F}_{\boldsymbol{\theta}} \left( \mathbf{S}_{x};\left\{\mathbf{r}_{x,t}^{(1)},\mathbf{r}_{x,t}^{(2)},\dots,\mathbf{r}_{x,t}^{(n)}\right\} \right).
\label{eq:fdm}
\end{equation}
The model is trained by minimizing the reconstruction objective $\|\hat{\mathbf{S}}_{x+t} - \mathbf{S}_{x+t}\|^2$. Under this formulation, the future observation $\mathbf{S}_{x+t}$ is determined entirely by the initial observation $\mathbf{S}_{x}$ and the quantized multi-scale latent representation $\mathbf{L}_{x,t}$. Therefore, the latent hierarchy $\mathbf{L}_{x,t}$ serves as the exclusive carrier of transition-related information required for future-state prediction.

\begin{algorithm}[t]
\caption{Multi-Scale Residual Quantization (MSRQ).}
\label{alg:msrq}
\begin{algorithmic}[1]
\REQUIRE IDM feature $\mathbf{f} \in \mathbb{R}^{C \times H \times W}$; scale set $\{p_{k}\}_{k=1}^{n}$ with $p_{n}=H$; shared codebook $\mathbf{Z}$; refinement convolutions $\{\varphi_{k}\}_{k=1}^{n}$.
\ENSURE Hierarchical action latent $\tilde{\mathbf{f}}$ for the FDM.
\STATE $\hat{\mathbf{f}} \leftarrow \mathbf{0}$, \ \ $\mathbf{e} \leftarrow \mathbf{f}$
\FOR{$k = 1$ \TO $n$}
    \STATE $\mathbf{z}^{(k)} \leftarrow \mathrm{Quantize}_{\mathbf{Z}}\bigl(\mathrm{Down}_{p_{k}}(\mathbf{e})\bigr)$
    \STATE $\mathbf{q}^{(k)} \leftarrow \varphi_{k}\bigl(\mathrm{Up}_{H \times W}(\mathbf{z}^{(k)})\bigr)$
    \STATE $\hat{\mathbf{f}} \leftarrow \hat{\mathbf{f}} + \mathbf{q}^{(k)}$, \ \ $\mathbf{e} \leftarrow \mathbf{e} - \mathbf{q}^{(k)}$
\ENDFOR
\STATE $\tilde{\mathbf{f}} \leftarrow \mathbf{f} + \mathrm{sg}\bigl(\hat{\mathbf{f}} - \mathbf{f}\bigr)$
\RETURN $\tilde{\mathbf{f}}$
\end{algorithmic}
\end{algorithm}

\subsection{Degeneration Constraint Branch}
\label{sec:degradation}

Learning latent actions through next-frame prediction is vulnerable to \emph{pixel shortcuts}, where appearance cues dominate motion modeling~\cite{liang2025clam,chen2024moto,hu2024video}.
Although the capacity hierarchy induced by multi-scale latent quantization can alleviate this issue, it does not by itself determine how transition-related information is allocated across scales.
As discussed in Section~\ref{sec:Findings}, predictions under a standard reconstruction objective remain sensitive to perturbations at multiple scales, suggesting that action-related transition information can remain distributed and coupled with appearance.
To reduce this leakage, we introduce a \emph{degeneration constraint}, a training-time mechanism designed to encourage transition-critical information to concentrate within the first-scale bottleneck.
As shown in Figure~\ref{fig:pipeline}(a), the degeneration branch runs a parallel forward pass through the same FDM decoder with the first scale corrupted, and directs the resulting prediction toward the initial observation $\mathbf{S}_{x}$, corresponding to a no-transition outcome.

We formalize this mechanism as follows.
Within the multi-scale representation $\mathbf{L}_{x,t}$, we designate the first-scale embedding as the \emph{action bottleneck}, denoted by $\mathbf{a}_{x,t}\triangleq\mathbf{r}_{x,t}^{(1)}$, and refer to the remaining scales as \emph{context latents}, denoted by $\mathbf{c}_{x,t}\triangleq \{\mathbf{r}_{x,t}^{(2)},\ldots,\mathbf{r}_{x,t}^{(n)}\}$, so that $\mathbf{L}_{x,t}=\{\mathbf{a}_{x,t}\}\cup\mathbf{c}_{x,t}$; each $\mathbf{r}_{x,t}^{(k)}$ is a quantized latent embedding rather than a discrete code index.
These context latents provide additional capacity for residual appearance, texture, and spatial details required for visual reconstruction.
The discrete indices associated with $\mathbf{a}_{x,t}$ are subsequently used as token-level pseudo-labels for VLA pretraining.
Under this partition, the FDM prediction in Equation~\ref{eq:fdm} is equivalently rewritten as
\begin{equation}
\hat{\mathbf{S}}_{x+t}
=
\mathrm{F}_{\boldsymbol{\theta}}
(\mathbf{S}_{x};\{\mathbf{a}_{x,t},\mathbf{c}_{x,t}\}).
\label{eq:fdm_decomp}
\end{equation}
The branch corrupts the pre-quantized first-scale feature $\mathbf{f}_{x,t}^{(1)}$ exactly as in Equation~\ref{eq:perturbation} with $k=1$, and then quantizes the corrupted feature in place of the clean one.
Writing $\mathbf{a}_{x,t}=\mathrm{Q}_{\mathbf{Z}}(\mathbf{f}_{x,t}^{(1)})$, where the subsequent upsampling and refinement steps of Algorithm~\ref{alg:msrq} are omitted for brevity, the corrupted embedding is
\begin{equation}
\tilde{\mathbf{a}}_{x,t}
=
\mathrm{Q}_{\mathbf{Z}}\!\left(
(1-\lambda)\mathbf{f}_{x,t}^{(1)}
+\lambda\boldsymbol{\epsilon}
\right),
\qquad
\boldsymbol{\epsilon}\sim
\mathcal{N}(\mathbf{0},\sigma_{1}^2\mathbf{I}).
\label{eq:degen_embedding}
\end{equation}
Here, $\sigma_{1}^2$ is matched to the empirical variance of $\mathbf{f}_{x,t}^{(1)}$ over the training data, so that the injected noise is on the same scale as the feature being corrupted.
The noise is resampled at every forward pass, whereas $\lambda$ is held fixed within each run; the value used in our experiments is reported in Section~\ref{sec:implementation_details}.
As in the disruption protocol, the perturbation is applied before the codebook lookup, so the decoder is conditioned on a corrupted continuous embedding rather than on a perturbed discrete index.

\subsection{Temporal Composition Branch}
\label{sec:temporal_composition}
The degeneration constraint encourages motion information to be concentrated within the first-scale action bottleneck. We further require this bottleneck to encode reusable transition dynamics rather than frame-specific reconstruction artifacts. The central intuition is that if $\mathbf{a}_{x,t}$ represents an abstract state transition, then the composition of adjacent transitions should produce a valid multi-step prediction. Based on this observation, we introduce a temporal composition branch, shown in Figure~\ref{fig:pipeline}(a).

Given three consecutive observations $\mathbf{S}_{x}$, $\mathbf{S}_{x+t}$, and $\mathbf{S}_{x+2t}$ sampled at an approximately uniform interval $t$ (with the second interval jittered around $t$ during training as specified in Section~\ref{sec:implementation_details}), the IDM encoder produces two first-scale action tokens: $\mathbf{a}_{x,t}$ corresponding to the transition from $\mathbf{S}_{x}$ to $\mathbf{S}_{x+t}$, and $\mathbf{a}_{x+t,t}$ corresponding to the transition from $\mathbf{S}_{x+t}$ to $\mathbf{S}_{x+2t}$. The temporal composition branch combines these two single-step actions and uses the resulting representation to predict the two-step outcome $\mathbf{S}_{x+2t}$ directly from $\mathbf{S}_{x}$:
\begin{equation}
\tilde{\mathbf{a}}_{x,2t} = \mathbf{a}_{x,t} + \mathbf{a}_{x+t,t},
\label{eq:add}
\end{equation}
\begin{equation}
\hat{\mathbf{S}}_{x+2t} = \mathrm{F}_{\boldsymbol{\theta}}(\mathbf{S}_{x};\; \tilde{\mathbf{a}}_{x,2t},\; \mathbf{c}_{x,t}).
\end{equation}
The summation in Equation~\ref{eq:add} is performed on the first-scale quantized embeddings, i.e., the continuous vectors obtained after codebook lookup and the subsequent residual refinement layer, rather than on raw encoder features or discrete code indices.
Additive composition is motivated by the observation that structured latent spaces often exhibit approximate linear compositionality~\cite{bengio2013representation,memisevic2013learning,upchurch2017deep}; it is a design choice, namely the simplest sequential prior consistent with the bottleneck constraint, rather than a property derived from the geometry of the codebook.

Two design choices jointly ensure that this composition does not exploit appearance shortcuts from the target frame $\mathbf{S}_{x+2t}$.
First, the composition is restricted to the first scale: the context tokens $\mathbf{c}_{x,t}$ are quantized exclusively from the first transition pair $(\mathbf{S}_{x}, \mathbf{S}_{x+t})$, so the second pair $(\mathbf{S}_{x+t}, \mathbf{S}_{x+2t})$ contributes only its first-scale code and never enters the residual decomposition.
Second, because the first scale also serves as the action bottleneck, the limited representational capacity of the first-scale token grid is insufficient to encode pixel-level appearance details, leaving transition dynamics as the only signal that can persist through the composition process.

\subsection{Training Objectives}
\label{sec:training_objectives}
The proposed framework is optimized using three complementary objectives corresponding to the reconstruction, degeneration, and temporal composition branches.

\noindent \textbf{Dynamics reconstruction loss.}
The multi-scale quantization branch is optimized using the straight-through estimator from VQ-VAE~\cite{van2017neural} together with the forward dynamics reconstruction objective:
\begin{equation}
\begin{aligned}
\mathcal{L}_{\mathrm{dynam}}
&=
\lambda_{\mathrm{vq}} \| \mathrm{sg}(\mathbf{f})-\hat{\mathbf{f}} \|^2
+
\beta \| \mathbf{f}-\mathrm{sg}(\hat{\mathbf{f}}) \|^2 \\
&\quad +
\lambda_{\mathrm{rec}} \|\hat{\mathbf{S}}_{x+t}-\mathbf{S}_{x+t}\|^2.
\end{aligned}
\end{equation}
Here, $\mathbf{f}$ denotes the encoder feature map, $\hat{\mathbf{f}}$ denotes its quantized approximation, $\mathrm{sg}(\cdot)$ denotes the stop-gradient operator, and $\lambda_{\mathrm{vq}}$, $\beta$, $\lambda_{\mathrm{rec}}$ balance the codebook, commitment, and reconstruction losses, respectively.

\noindent \textbf{Degeneration loss.}
To enforce the first-scale bottleneck as the primary carrier of transition information, the corrupted branch is trained to reconstruct the previous observation:
\begin{equation}
\mathcal{L}_{\mathrm{degen}}
=
\|\hat{\mathbf{S}}_{x+t}^{\mathrm{deg}}-\mathbf{S}_{x}\|^2,
\end{equation}
where the corrupted prediction is denoted by
\begin{equation}
\hat{\mathbf{S}}_{x+t}^{\mathrm{deg}}
=
\mathrm{F}_{\boldsymbol{\theta}}(\mathbf{S}_{x};\tilde{\mathbf{a}}_{x,t},\mathbf{c}_{x,t}).
\end{equation}
Codebook embeddings are detached from gradient updates in this branch to prevent codebook collapse.

\noindent \textbf{Temporal composition loss.}
To encourage reusable and compositional action representations, the prediction generated from composed action tokens is supervised using
\begin{equation}
\mathcal{L}_{\mathrm{comp}}
=
\|\hat{\mathbf{S}}_{x+2t}-\mathbf{S}_{x+2t}\|^2.
\end{equation}
\noindent \textbf{Overall objective.}
The final training objective combines all three losses:
\begin{equation}
\mathcal{L}_{\mathrm{total}}
=
\mathcal{L}_{\mathrm{dynam}}
+
\lambda_{\mathrm{d}} \mathcal{L}_{\mathrm{degen}}
+
\lambda_{\mathrm{c}} \mathcal{L}_{\mathrm{comp}}.
\end{equation}

\begin{figure}[t]
    \centering
    \includegraphics[width=1\linewidth]{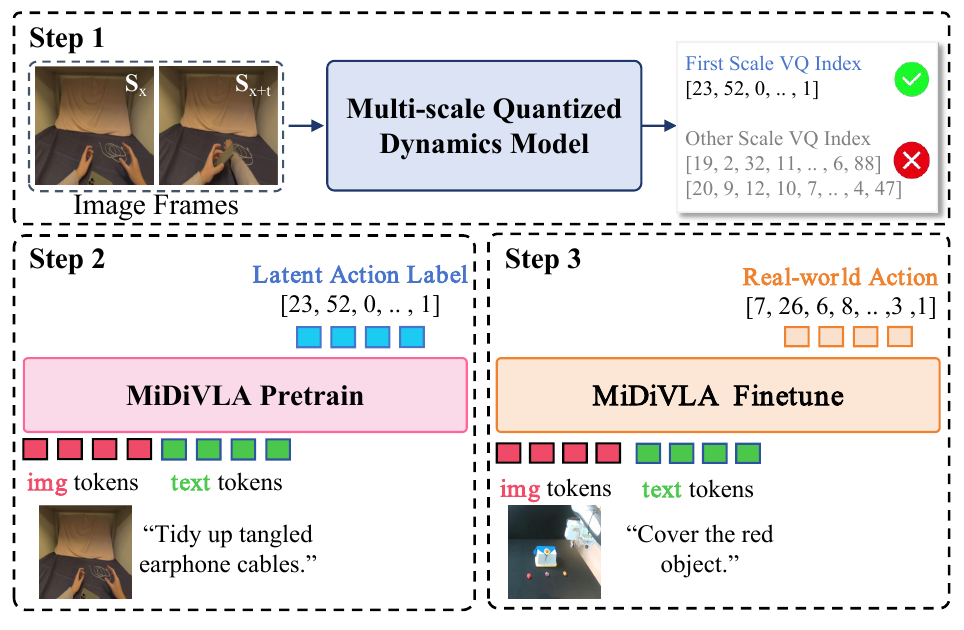}
    \caption{\textbf{MiDiVLA training pipeline with first-scale latent-action inference.}
    Step 1: given Internet video frame pairs, the trained multi-scale dynamics model infers latent tokens, and only the first-scale action-bottleneck tokens are retained as pseudo action labels. Step 2: the VLA model is autoregressively pretrained to predict these latent action tokens from image and language inputs. Step 3: the pretrained VLA model is fine-tuned on a small set of real robot trajectories by attaching an executable action head that maps the learned latent-action representation to low-level robot commands.}
    \label{fig:fintune}
\end{figure}

\subsection{Vision-Language-Action Model Training}
\label{sec:vla}
The overall training pipeline is illustrated in Figure~\ref{fig:fintune}.
We leverage the inverse-dynamics encoder of our multi-scale quantized dynamics model to annotate every video transition with the first-scale action-bottleneck tokens $\mathbf{a}_{x,t}$; the higher-scale context latents $\mathbf{c}_{x,t}$ (Section~\ref{sec:degradation}) are not used during VLA pretraining. Treating $\mathbf{a}_{x,t}$ as pseudo-labels, we train a vision-language-action model on top of a frozen VQGAN~\cite{esser2021taming} visual tokenizer and a LWM-Chat-1M~\cite{liu2024world} language backbone; a lightweight latent-action head with vocabulary size equal to the codebook size is attached for token prediction.

For each sample, we serialize the visual tokens $\mathbf{v}$, the instruction tokens $\mathbf{w}$, and the discrete indices of the first-scale action tokens $\mathbf{a}_{x,t}$, denoted by $\mathbf{a}$, into a single causal sequence
\begin{equation}
\mathbf{u} \;=\; [\,\mathbf{v},\;\mathbf{w},\;\mathbf{a}\,].
\label{eq:vla_sequence}
\end{equation}
The VLA model, with parameters $\boldsymbol{\psi}$ distinct from the dynamics-model parameters $\boldsymbol{\theta}$, is trained with a selective autoregressive objective that supervises only the positions occupied by action tokens:
\begin{equation}
\mathcal{L}_{\mathrm{VLA}}
=
-\frac{1}{B}\sum_{b=1}^{B}
\frac{1}{|\mathcal{P}_{b}|}
\sum_{j\in\mathcal{P}_{b}}
\log p_{\boldsymbol{\psi}}\!\left(u_{b,j}\,\middle|\,\mathbf{u}_{b,<j}\right),
\label{eq:vla_loss}
\end{equation}
where $B$ is the batch size, $u_{b,j}$ denotes the $j$-th token of the $b$-th sequence, $\mathbf{u}_{b,<j}$ denotes its preceding tokens, and $\mathcal{P}_{b}$ denotes the index set of action-token positions in the $b$-th sequence.
Tokens in $\mathbf{w}$ and $\mathbf{v}$ therefore serve purely as conditioning context, concentrating the gradient signal on the latent-action targets and preventing the model from wasting capacity on reconstructing appearance.

Since latent actions are not directly executable on physical hardware, we adapt the pretrained model to real-world control following LAPA~\cite{ye2024latent}. We collect a small set of teleoperated trajectories with ground-truth low-level actions, discretize each action dimension into a shared vocabulary, and fine-tune the entire model end-to-end. A new action head, attached after the penultimate latent-action layer, decodes the conditioned representation into executable robot commands, while the latent-action head remains an auxiliary supervision signal during this stage.

\section{Datasets and Benchmarks}

\subsection{Training Datasets}
\label{sec:training_datasets}

We train the multi-scale quantized dynamics model using three complementary video datasets that collectively cover third-person, egocentric, and robot-embodied perspectives.

\noindent\textbf{Something-Something V2}~(SSv2)~\cite{goyal2017something} contains 220K short video clips depicting 174 predefined object interaction categories, such as ``pushing something from left to right'' and ``picking something up''. The controlled camera viewpoint and object-centric composition provide dense manipulation-related transition dynamics with limited background interference, making the dataset well suited for learning the factorization of action and appearance information.

\noindent\textbf{EgoDex}~\cite{hoque2025egodex} is a large-scale egocentric dexterous manipulation dataset containing 829 hours of video together with paired 3D hand and finger tracking annotations. Its close-range viewpoint and diverse grasping behaviors complement SSv2 by providing dexterous manipulation dynamics that more closely resemble robotic end-effector motions.
% We curate a subset of 140,654 video clips for dynamics model training.

\noindent\textbf{BridgeData V2}~\cite{walke2023bridgedata} is a large-scale robotic manipulation dataset collected using a WidowX 250 robot arm across 24 environments and containing more than 60K trajectories. Each trajectory consists of RGB observations paired with 7-DoF end-effector actions (6D pose displacement and gripper control). We only use the video observations from this dataset for dynamics model training.

\subsection{Evaluation Benchmarks}
\label{sec:benchmarks}

We evaluate MiDiVLA from three complementary perspectives: latent representation quality (LARY~\cite{nie2026lary}), simulated policy performance (SimplerEnv~\cite{li2024evaluating}), and real-world manipulation performance.

\noindent\textbf{LARY}~\cite{nie2026lary} is a unified benchmark for evaluating latent action representations along two complementary dimensions. The \emph{semantic} dimension assesses whether learned action tokens capture high-level behavioral semantics through action classification across 151 categories, covering both atomic manipulation primitives and composite multi-step behaviors. The \emph{physical} dimension evaluates whether the learned tokens support fine-grained control mapping through action regression on multiple robotic platforms. LARY aggregates data from 11 robotic platforms, including more than 1.2M video clips, 620K image pairs, and 595K robot trajectories, thereby providing a comprehensive assessment of representation quality that is independent of any particular downstream policy architecture.

\noindent\textbf{SimplerEnv}~\cite{li2024evaluating} provides simulated evaluation environments that closely reproduce real-world manipulation settings for both Google Robot and WidowX (BridgeData V2) platforms. The benchmark mitigates the sim-to-real gap through careful system identification and visual domain alignment, and it demonstrates a strong Pearson correlation between simulated and real-world policy performance.

\noindent\textbf{Real-World Manipulation.} Real-world experiments are conducted on a 7-DoF Franka Research 3 robotic arm. We evaluate four instruction-conditioned manipulation tasks: (1)~\emph{Put Carrot on Plate}, (2)~\emph{Knock Down Boxes}, (3)~\emph{Stack Cups}, and (4)~\emph{Pick Any Fruits}. These tasks cover single-step pick-and-place, target-directed pushing, multi-step stacking, and instruction-conditioned object selection, thereby spanning diverse object categories and manipulation scenarios. For fine-tuning, we collect 100 successful trajectories per task using different object instances. Following~\cite{kim2024openvla,ye2024latent}, we report two complementary metrics: the task-level \emph{success rate}, which credits only fully completed rollouts, and a partial-credit \emph{score}, which assigns intermediate rewards for sub-goal completion, namely $0.25$ for locating the correct object, $0.5$ for grasping it, and $1.0$ for full task completion.

\begin{table*}[t]
\centering
\caption{LARY semantic evaluation in terms of action classification accuracy.}
\label{tab:lary_classification}
\small
\setlength{\tabcolsep}{3pt}
\begin{tabular*}{\textwidth}{@{\extracolsep{\fill}}lccccc@{}}
\toprule
\multirow{2}{*}{\textbf{Model}} &
\multirow{2}{*}{\textbf{Paradigm}} &
\multirow{2}{*}{\textbf{Params (M)}} &
\multicolumn{3}{c}{\textbf{Classification Accuracy}$\uparrow$} \\
\cmidrule(lr){4-6}
& & & \textbf{Avg.} & \textit{Composite Human} & \textit{Composite Robot} \\
\midrule
LAPA~\cite{ye2024latent} & \multirow{3}{*}{Embodied LAM} & 343.80 & 19.13 & 14.61 & 23.64 \\
UniVLA~\cite{bu2025univla} & & 287.75 & 18.82 & 19.08 & 18.56 \\
villa-X~\cite{chen2025villa} & & 238.71 & 23.85 & 17.80 & 29.90 \\
\midrule
LAPA-MAGVIT2~\cite{Fang_O2-MAGVIT2} &\multirow{4}{*}{General LAM} & 116.40 & 44.62 & \underline{59.70} & 29.53\\
LAPA-SigLIP2~\cite{tschannen2025siglip}  & & 200.83 & 42.09 & 54.74 & 29.44\\
LAPA-DINOv2~\cite{oquab2023dinov2} &  & 473.69 & 45.03 & 55.86 & \underline{34.19} \\
LAPA-DINOv3~\cite{simeoni2025dinov3} & & 472.45 & \underline{45.62} & \textbf{64.19} & 27.04\\
\midrule
% MiDiVLA (Bridge V2) & Embodied LAM & 347.82 & 30.82 & 30.14 & 31.49 \\
\textbf{MiDiVLA (Ours)} & Embodied LAM & 347.82 & \textbf{51.08} & 46.71 & \textbf{55.45}\\
\bottomrule
\end{tabular*}
\par\vspace{4pt}
\begin{minipage}{\textwidth}
\footnotesize
Higher is better. Best results are in \textbf{bold}, and second-best results are \underline{underlined}. MiDiVLA is pretrained on EgoDex~\cite{hoque2025egodex}.
\end{minipage}
\end{table*}

\begin{table*}[t]
\centering
\caption{LARY physical evaluation in terms of regression MSE.}
\label{tab:lary_regression}
\small
\setlength{\tabcolsep}{2pt}
\begin{tabular*}{\textwidth}{@{\extracolsep{\fill}}l>{\footnotesize}ccccccc@{}}
\toprule
\multirow{2}{*}{\textbf{Model}} &
\multirow{2}{*}{{\small\textbf{Paradigm}}} &
\multirow{2}{*}{\textbf{Params (M)}} &
\multicolumn{5}{c}{\textbf{Regression MSE}$\downarrow$} \\
\cmidrule(lr){4-8}
& & & \textbf{Avg.} & \textbf{CALVIN} & \textbf{VLABench} & \textbf{RoboCOIN} & \textbf{AgiBotWorld-Beta}\\
\midrule
LAPA~\cite{ye2024latent} & \multirow{3}{*}{Embodied LAM} & 343.80 & 0.97 & 0.96 & 0.95 & 0.96 & 1.00 \\
UniVLA~\cite{bu2025univla} & & 287.75 & 0.87 & 0.82 & 0.74 & 0.94 & 0.97 \\
villa-X~\cite{chen2025villa}  & & 238.71 & 0.87 & 0.86 & 0.72 & 0.94 & 0.97 \\
\midrule
LAPA-MAGVIT2~\cite{Fang_O2-MAGVIT2}&\multirow{4}{*}{General LAM}   & 116.40 & 0.65 & 0.59 & 0.36 & \underline{0.80} & \textbf{0.83}\\
LAPA-SigLIP2~\cite{tschannen2025siglip}&  & 200.83 & 0.66 & 0.58& 0.30 & 0.86 & 0.88\\
LAPA-DINOv2~\cite{oquab2023dinov2}& & 473.69 & 0.63 & 0.55& \underline{0.26} & 0.85 & 0.86\\
LAPA-DINOv3~\cite{simeoni2025dinov3}& & 472.45 & \underline{0.60} & \textbf{0.50} & \textbf{0.25} & 0.82 & \underline{0.84} \\
\midrule
% MiDiVLA (Bridge V2) & Embodied LAM & 347.82 & 0.76 & 0.74 & 0.55 & \underline{0.78} & 0.96\\
\textbf{MiDiVLA (Ours)} & Embodied LAM & 347.82 & \textbf{0.58} & \underline{0.54} & 0.32 & \textbf{0.59} & 0.86\\
\bottomrule
\end{tabular*}
\par\vspace{4pt}
\begin{minipage}{\textwidth}
\footnotesize
Lower is better. Best results are in \textbf{bold}, and second-best results are \underline{underlined}. MiDiVLA is pretrained on EgoDex~\cite{hoque2025egodex}.
\end{minipage}
\end{table*}

\section{Experiments}
\label{sec:experiments}

We evaluate MiDiVLA from representation quality to downstream robot execution. The experiments are organized around three questions. 
\textbf{Q1:} Does the learned bottleneck encode meaningful latent actions rather than appearance shortcuts? 
\textbf{Q2:} Do these latent actions improve instruction-conditioned manipulation policies in both simulation and real-world execution? 
\textbf{Q3:} How do degeneration regularization, scale configuration, and pretraining data scale affect the final policy performance?

\subsection{Implementation Details}
\label{sec:implementation_details}

\begin{figure}[t]
    \centering
    \includegraphics[width=1\linewidth]{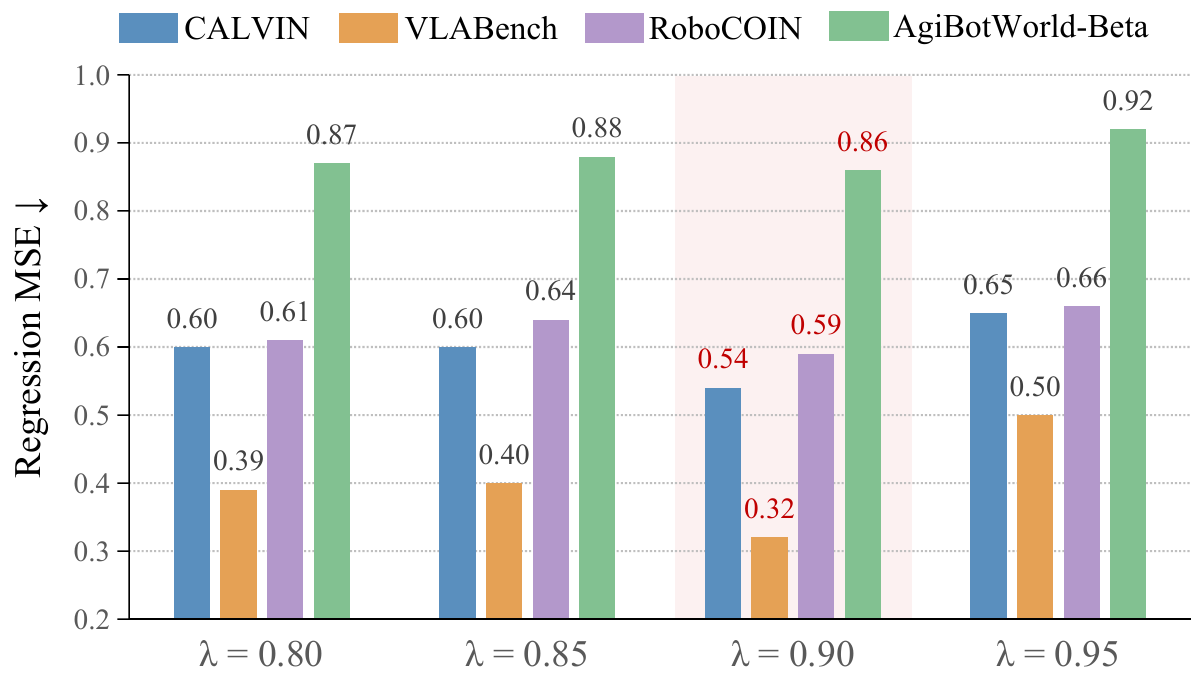}
    \caption{\textbf{Ablation of the degeneration noise ratio $\lambda$.}
    LARY regression MSE ($\downarrow$) on four benchmarks. The shaded $\lambda=0.90$ is adopted by MiDiVLA.}
    \label{fig:lambda_ablation}
\end{figure}

\noindent\textbf{Multi-scale quantized dynamics model.}
We discretize inter-frame action changes with a multi-scale quantized dynamics model. All input frames are resized to $256\times 256$. The model dimension is $1024$, the quantization dimension is $8$, and the codebook size is $128$. Both encoder and decoder are spatial-temporal Transformers with depth $8$, $16$ attention heads, and head dimension $64$. Multi-scale quantization uses scales $(3,4,5)$, producing $9+16+25=50$ latent tokens per transition. 
The quantization residual ratio is $0.5$, and residual quantization is shared across layers. We use z-normalized cosine quantization and set the VQ-VAE commitment factor to $\beta=0.25$. 
During training, each sample contains three frames, $\mathbf{S}_{x}$, $\mathbf{S}_{x+t}$, and $\mathbf{S}_{x+t+\Delta}$. For Something-Something V2~\cite{goyal2017something} and EgoDex~\cite{hoque2025egodex}, $t=30$ and $\Delta$ is randomly sampled from $[25,35]$; for BridgeData V2~\cite{walke2023bridgedata}, $t=10$ and $\Delta$ is sampled from $[8,15]$. The loss weights are set as follows: the reconstruction weight $\lambda_{\mathrm{rec}}=1.0$, the vector-quantization weight $\lambda_{\mathrm{vq}}=0.1$, and the degeneration weight $\lambda_{\mathrm{d}}=0.05$. The temporal-composition weight $\lambda_{\mathrm{c}}$ follows a warm-up schedule: $\lambda_{\mathrm{c}}=0$ for the first 20K steps, linearly increases from 20K to 30K steps, and is fixed to $0.05$ afterward. The degeneration noise ratio is fixed to $\lambda=0.90$, following the ablation in Figure~\ref{fig:lambda_ablation}. We train the multi-scale quantized dynamics model with AdamW using learning rate $4\times10^{-5}$, batch size $64$, and gradient clipping $0.5$.

\begin{figure*}[t] 
  \centering 
  \includegraphics[width=1\linewidth]{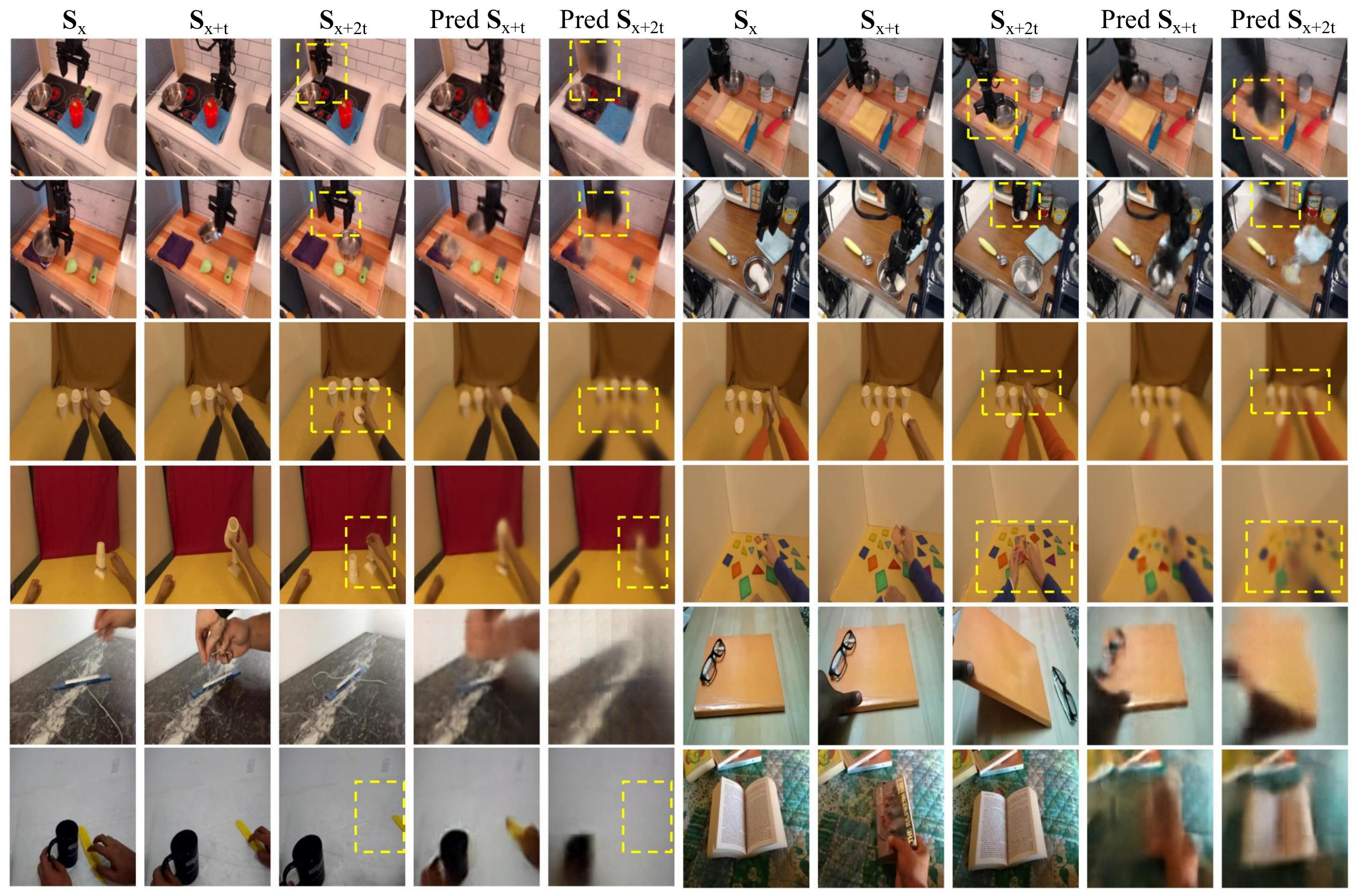} 
  \caption{\textbf{Qualitative forward dynamics prediction.} Given observed frames $\mathbf{S}_{x}$, $\mathbf{S}_{x+t}$, and $\mathbf{S}_{x+2t}$, MiDiVLA predicts $\mathrm{Pred}~\mathbf{S}_{x+t}$ and $\mathrm{Pred}~\mathbf{S}_{x+2t}$ using the learned first-scale latent action bottleneck. } 
  \label{fig:thirdbanch} 
\end{figure*}

\begin{figure}[t]
    \centering
    \includegraphics[width=\linewidth]{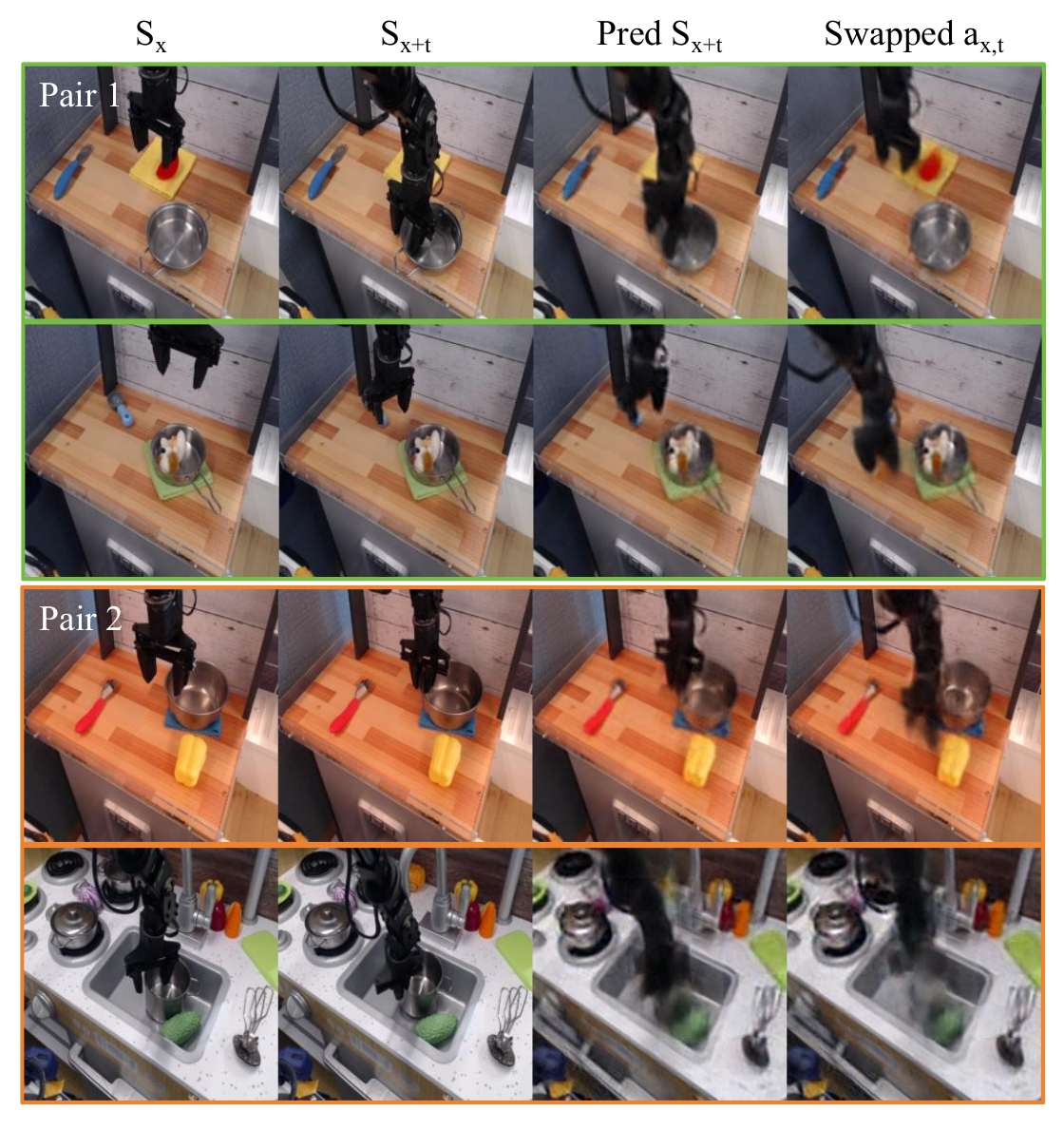}
    \caption{\textbf{Cross-scene first-scale latent action transfer.} Each pair of rows contains two visually distinct scenes. \textbf{Pred}~$\mathbf{S}_{x+t}$ uses the scene's own $\mathbf{a}_{x,t}$. \textbf{Swapped}~$\mathbf{a}_{x,t}$ uses the first-scale latent from the paired scene while retaining the original higher-scale context $\mathbf{c}_{x,t}$. The transferred latent produces a consistent end-effector motion in the new visual context, providing qualitative evidence of appearance-robust transition encoding.}
    \label{fig:latent_swap}
\end{figure}

\noindent\textbf{VLA training.}
The VLA model is built on a LWM-Chat-1M language backbone~\cite{liu2024world} and a frozen VQGAN visual tokenizer~\cite{esser2021taming}. For a fair comparison, LAPA, UniVLA, and MiDiVLA all share the same backbone and tokenizer, and only the dynamics module that produces latent action tokens varies across methods.
VLA latent pretraining uses 8 NVIDIA A800 GPUs with bf16 precision and AdamW optimization with learning rate $2.5\times10^{-5}$, weight decay $0$, batch size $256$, sequence length $400$, and 18K training steps. For downstream fine-tuning, each sample contains 7 low-level action tokens and the 9 first-scale action-bottleneck tokens. We use AdamW with learning rate $2.5\times10^{-5}$, weight decay $0$, batch size $128$, sequence length $400$, and 1.5K training steps.

\subsection{Latent Action Representation Quality}
\label{sec:representation_results}

A useful latent-action representation should capture transferable transition concepts, generalize across embodiments, remain stable over different temporal horizons, and support future-state prediction. We evaluate these properties in Tables~\ref{tab:lary_classification} and~\ref{tab:lary_regression} before downstream policy fine-tuning, so that the results reflect representation quality rather than gains from policy optimization. 
MiDiVLA in this subsection is pretrained solely on egocentric human videos. 
This evaluation addresses Q1. 

We follow the LARY protocol~\cite{nie2026lary}. LARY groups methods into Embodied LAMs and General LAMs. The Embodied LAM group contains LAPA~\cite{ye2024latent}, UniVLA~\cite{bu2025univla}, and villa-X~\cite{chen2025villa}, which are designed specifically for VLA systems.
The General LAM group contains LAPA-DINOv2~\cite{oquab2023dinov2}, LAPA-DINOv3~\cite{simeoni2025dinov3}, LAPA-SigLIP2~\cite{tschannen2025siglip}, and LAPA-MAGVIT2~\cite{Fang_O2-MAGVIT2}. 
These methods use frozen large-scale visual backbones to reduce appearance shortcuts. 
The comparison therefore tests whether MiDiVLA can obtain similarly strong representations through its bottleneck design without an externally pretrained vision encoder in the dynamics model.

\begin{table}[t]
\centering
\caption{Temporal stride robustness on the VLABench split of LARY.}
\label{tab:lary_time}
\setlength{\tabcolsep}{3pt}
\resizebox{\columnwidth}{!}{%
\begin{tabular}{lcccc}
\toprule
\multirow{2}{*}{\textbf{Model}} &
\multicolumn{4}{c}{\textbf{Regression MSE}$\downarrow$} \\
\cmidrule(lr){2-5}
& \textbf{stride=5} & \textbf{stride=15} & \textbf{stride=30} & \textbf{Avg.} \\
\midrule
LAPA~\cite{ye2024latent} & 0.95 & 0.87 & 0.77 & 0.86 \\
UniVLA~\cite{bu2025univla} & 0.74 & \underline{0.68} & 0.69 & 0.70 \\
villa-X~\cite{chen2025villa} & \underline{0.72} & 0.70 & \underline{0.66} & \underline{0.69} \\
\midrule
\textbf{MiDiVLA (Ours)} & \textbf{0.32} & \textbf{0.32} & \textbf{0.39} & \textbf{0.34}\\
\bottomrule
\end{tabular}%
}
\par\vspace{4pt}
\begin{minipage}{\columnwidth}
\footnotesize
Regression MSE ($\downarrow$) on the VLABench split of LARY at temporal strides $\{5, 15, 30\}$ and their average. 
Best results are in \textbf{bold}, and second-best results are \underline{underlined}. 
\end{minipage}
\end{table}
\begin{table*}[t]
\centering
\caption{Performance comparison on four manipulation tasks from the SimplerEnv benchmark.}
\label{tab:main}
\resizebox{\textwidth}{!}{
\begin{tabular}{llcccccccccc}
\toprule
\multirow{2}{*}{\textbf{Pretrain Data}} &
\multirow{2}{*}{\textbf{Method}} &
\multicolumn{2}{c}{\textbf{Stack G2Y}} &
\multicolumn{2}{c}{\textbf{Carrot2Plate}} &
\multicolumn{2}{c}{\textbf{Spoon2Towel}} &
\multicolumn{2}{c}{\textbf{Eggplant2Bask}} &
\multicolumn{2}{c}{\textbf{Avg}} \\
\cmidrule(lr){3-4}\cmidrule(lr){5-6}\cmidrule(lr){7-8}\cmidrule(lr){9-10}\cmidrule(lr){11-12}
& & Grasp$\uparrow$ & Succ.$\uparrow$
& Grasp$\uparrow$ & Succ.$\uparrow$
& Grasp$\uparrow$ & Succ.$\uparrow$
& Grasp$\uparrow$ & Succ.$\uparrow$
& Grasp$\uparrow$ & Succ.$\uparrow$ \\
\midrule
\multirow{5}{*}{SSv2~\cite{goyal2017something}}
& UniPi~\cite{du2023learning} & 2.7 & 0.0 & 31.7 & 1.3 & 21.7 & 1.3 & 6.8 & 0.0 & 15.7 & 0.7 \\
& VPT~\cite{baker2022video} & \textbf{66.7} & 50.0 & 45.8 & 29.1 & 70.8 & 37.5 & \textbf{91.6} & \textbf{66.7} & \textbf{68.7} & 45.8 \\
& LAPA~\cite{ye2024latent} & 58.3 & 50.0 & \textbf{62.5} & \textbf{50.0} & 75.0 & 50.0 & 70.8 & 58.3 & 66.7 & 52.1 \\
& UniVLA~\cite{bu2025univla} & \textbf{66.7} & \textbf{62.5} & 45.8 & 37.5 & 75.0 & 70.8 & 62.5 & 50.0 & 62.5 & 55.2 \\
& \textbf{MiDiVLA (Ours)} & 62.5 & \textbf{62.5} & 54.2 & 41.7 & \textbf{79.2} & \textbf{75.0} & 70.8 & 62.5 & 66.7 & \textbf{60.4} \\
\midrule
\multirow{6}{*}{BridgeData V2~\cite{walke2023bridgedata}}
& UniPi~\cite{du2023learning} & 20.8 & 2.7 & 33.2 & 2.7 & 22.2 & 0.0 & 16.0 & 0.0 & 23.1 & 1.3 \\
& VPT~\cite{baker2022video} & 62.5 & 45.8 & 54.2 & 37.5 & 79.2 & 70.8 & 70.8 & 50.0 & 66.7 & 51.0 \\
& LAPA~\cite{ye2024latent} & 62.5 & \textbf{54.2} & \textbf{58.3} & 45.8 & \textbf{83.3} & 70.8 & \textbf{83.3} & 58.3 & \textbf{71.9} & 57.3 \\
& UniVLA~\cite{bu2025univla} & 58.3 & 45.8 & 50.0 & 45.8 & 75.0 & 70.8 & 79.2 & 62.5 & 65.6  & 56.2 \\
& villa-X$^\dagger$~\cite{chen2025villa} & 58.3 & 50.0 & 50.0 & 45.8 & 79.2 & 70.8 & 75.0 & \textbf{66.7} & 65.6 & 58.3\\
& \textbf{MiDiVLA (Ours)} & \textbf{66.7} & 50.0 & 50.0 & \textbf{50.0} & 79.2 & \textbf{75.0} & 66.7 & 62.5 & 65.6 & \textbf{59.4} \\
\midrule
\multirow{3}{*}{EgoDex~\cite{hoque2025egodex}}
& LAPA~\cite{ye2024latent} & \textbf{62.5} & 50.0 & 45.8 & 37.5 & 70.8 & 58.3 & \textbf{75.0} & 62.5 & 63.5 & 52.1 \\
& UniVLA~\cite{bu2025univla} & 58.3 & 54.2 & 45.8 & 45.8 & 75.0 & 66.7 & 66.7 & 62.5 & 61.5 & 57.3\\
& \textbf{MiDiVLA (Ours)} & \textbf{62.5} & \textbf{62.5} & \textbf{54.2} & \textbf{50.0} & \textbf{83.3} & \textbf{79.2} & \textbf{75.0} & \textbf{66.7} & \textbf{68.8} & \textbf{64.6} \\
\bottomrule
\end{tabular}
}
\par\vspace{4pt}
\begin{minipage}{\textwidth}
\footnotesize
Methods are grouped according to their pretraining data, and best results within each group are in \textbf{bold}. $^\dagger$~villa-X uses proprioceptive robot-state and ground-truth action supervision to constrain its latent representation, whereas MiDiVLA trains its dynamics model solely from RGB observations and does not use the accompanying robot-action or hand-tracking annotations.
\end{minipage}
\end{table*}

\noindent\textbf{Semantic discriminability.}
Table~\ref{tab:lary_classification} reports the LARY semantic probing results.
The probe measures whether action categories are linearly separable in the latent space of a frozen model. MiDiVLA reaches an average classification accuracy of $51.08\%$. The strongest Embodied LAM baseline, villa-X, reaches $23.85\%$, while LAPA and UniVLA reach $19.13\%$ and $18.82\%$, respectively.
MiDiVLA therefore more than doubles the accuracy of the strongest Embodied LAM baseline. 
The gain is concentrated on Composite Robot, where MiDiVLA reaches $55.45\%$ compared with $34.19\%$ for the strongest General LAM on this split.
On Composite Human, the General LAMs remain ahead ($64.19\%$ for LAPA-DINOv3 versus $46.71\%$), which is consistent with their frozen large-scale visual backbones being trained on human-centric web imagery. 
Since the dynamics encoder of MiDiVLA is trained from scratch on the same video corpus used for latent-action learning, this result suggests that the first-scale bottleneck provides a viable alternative to importing an external visual backbone when the target domain is robot manipulation.

\noindent\textbf{Physical actionability.}
Table~\ref{tab:lary_regression} evaluates how accurately each representation can be mapped to continuous robot actions. MiDiVLA achieves the lowest average MSE at $0.58$, compared with $0.60$ for LAPA-DINOv3, the strongest General LAM by average performance, and $0.87$ for the strongest Embodied LAM baseline.

The per-dataset breakdown shows that this advantage is not uniform. 
The clearest margin appears on RoboCOIN~\cite{wu2025robocoin}, where MiDiVLA reduces the MSE from $0.80$ to $0.59$. 
RoboCOIN involves bimanual coordination, so its regression targets depend on the full transition rather than on a single end-effector displacement, which favors representations that retain transition structure. On CALVIN~\cite{mees2022calvin} ($0.54$), VLABench~\cite{zhang2025vlabench} ($0.32$), and AgiBotWorld-Beta~\cite{bu2025agibot} ($0.86$), MiDiVLA is comparable to but does not surpass the best General LAM. 
These three settings use fixed camera viewpoints and visually regular scenes, where appearance cues are already informative for the regression target and a frozen large-scale backbone is therefore competitive. 
The overall comparison indicates that MiDiVLA improves average cross-platform action regression without an external vision backbone, with the gain concentrated on the setting that depends most on transition information.

\noindent\textbf{Temporal stride analysis.}
Table~\ref{tab:lary_time} evaluates regression performance over temporal strides of $5$, $15$, and $30$ frames. 
MiDiVLA obtains MSE values of $0.32$, $0.32$, and $0.39$, yielding the best average of $0.34$. Its nearly unchanged performance between the first two strides indicates that the bottleneck remains stable over different transition intervals. 
In comparison, LAPA obtains errors of $0.95$, $0.87$, and $0.77$, with an average of $0.86$.

\noindent\textbf{Qualitative forward dynamics.}
Figure~\ref{fig:thirdbanch} shows predictions over one-step and two-step transitions. MiDiVLA combines first-scale action tokens with higher-scale appearance context to reconstruct the corresponding future observations.
Across the displayed scenes, the predictions preserve object identity, spatial configuration, and the direction of manipulation.

Figure~\ref{fig:latent_swap} further evaluates appearance robustness through cross-scene latent transfer. We exchange the first-scale action latents between visually different scenes while retaining the recipient scene's higher-scale context. The transferred latent reproduces the corresponding end-effector motion without replacing the recipient scene's visual appearance.
This behavior supports the intended separation between transferable transition dynamics and scene-specific context.

% \begin{figure}[t] 
%   \centering 
%   \includegraphics[width=1\linewidth]{pami/figure/attention.pdf} 
%   \caption{\textbf{VLA Model Training.} In step 2, the model is autoregressively pretrained to predict latent action tokens from visual and textual inputs, where the input sequence consists of image, text, action-bottleneck tokens, and appearance/context tokens. In step 3, the model is fine-tuned on real robot trajectories, and a new action head is added to map the learned latent actions to discrete real-world actions.} 
%   \label{fig:attention} 
% \end{figure}

\begin{figure*}[t]
  \centering
  \includegraphics[width=1\linewidth]{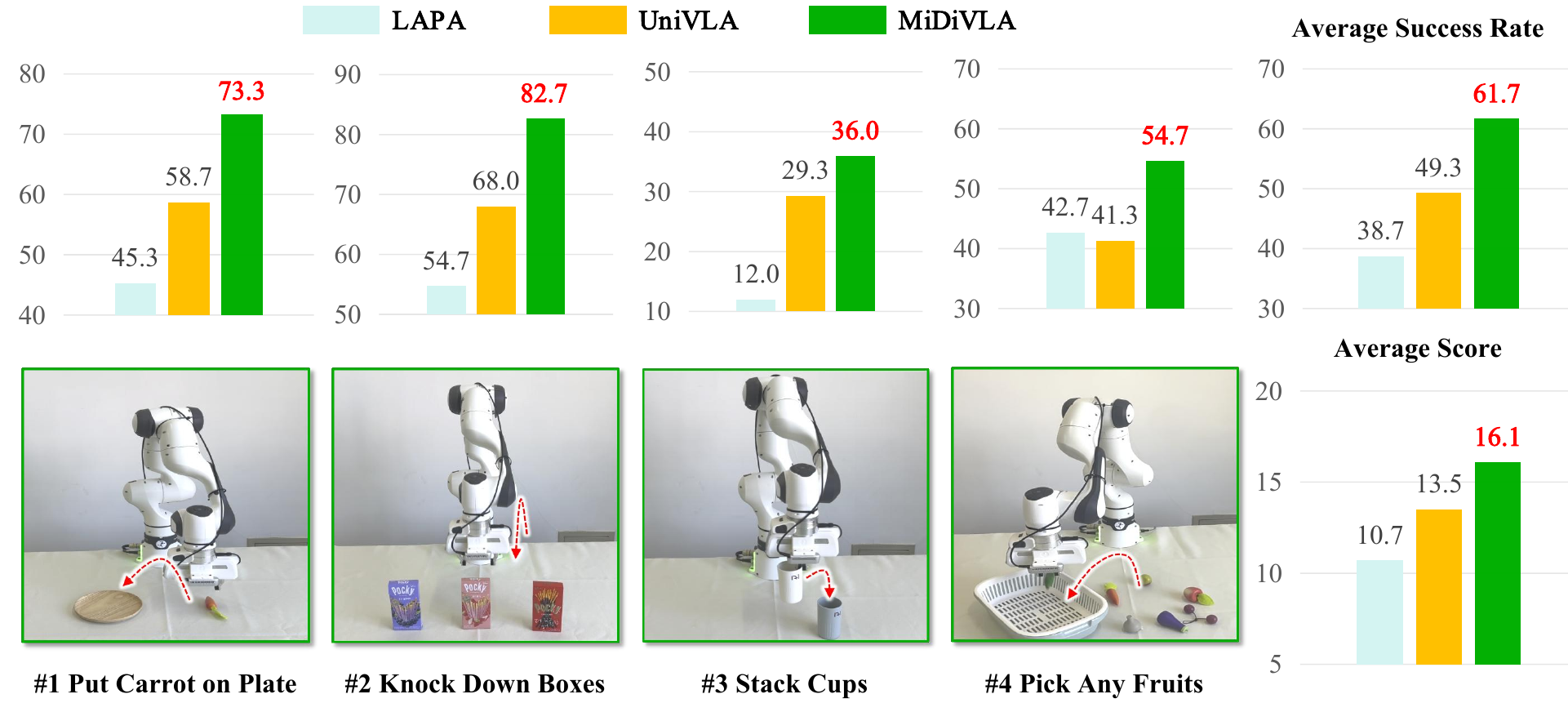}
  \caption{\textbf{Real-world manipulation results.}
  Per-task success rate and aggregate metrics on a 7-DoF Franka Research~3 platform. MiDiVLA outperforms LAPA~\cite{ye2024latent} and UniVLA~\cite{bu2025univla} on every task and on both aggregate metrics.}
  \label{fig:realword}
\end{figure*}

\subsection{Simulated Manipulation Experiments}

Table~\ref{tab:main} reports the success rates on four manipulation tasks in SimplerEnv under three pretraining settings. Together with the real-world evaluation in Section~\ref{sec:real_world}, this experiment addresses Q2.

\noindent \textbf{Comparison with existing methods.}
MiDiVLA consistently outperforms the latent-action baselines LAPA and UniVLA across all pretraining sources. Under SSv2, EgoDex, and BridgeData V2 pretraining, MiDiVLA achieves average success rates of 60.4\%, 64.6\%, and 59.4\%. 
The consistent improvements observed across diverse pretraining sources suggest that the performance gains primarily result from the proposed multi-scale action-appearance factorization framework rather than from dataset-specific visual characteristics.
Notably, although villa-X explicitly grounds its latent space with proprioceptive robot-state and action supervision, MiDiVLA learns latent actions without action annotations and still achieves a higher average success rate under BridgeData V2 pretraining (59.4\% vs.\ 58.3\%).

\noindent \textbf{Effect of the pretraining source.}
As shown in Table~\ref{tab:main}, EgoDex delivers the strongest downstream performance among the three pretraining sources. This advantage is attributed to the rich hand-object interactions and diverse motion patterns contained in EgoDex, which provide informative supervisory signals for learning transferable action representations.

Overall, the results in SimplerEnv demonstrate that MiDiVLA learns robust and transferable action representations that generalize effectively across different pretraining sources and manipulation tasks. The learned representations are further evaluated on a Franka Research 3 platform through multiple instruction-conditioned real-world manipulation tasks.

\subsection{Real-World Manipulation Experiments}
\label{sec:real_world}

Using the same fine-tuning budget and EgoDex pretraining configuration, we compare MiDiVLA with LAPA~\cite{ye2024latent} and UniVLA~\cite{bu2025univla}.
Each method is evaluated with three random seeds and 25 rollouts per seed for each task. 
As shown in Figure~\ref{fig:realword}, the success rates of LAPA, UniVLA, and MiDiVLA are $45.3\%/58.7\%/73.3\%$ for \emph{Put Carrot on Plate}, $54.7\%/68.0\%/82.7\%$ for \emph{Knock Down Boxes}, $12.0\%/29.3\%/36.0\%$ for \emph{Stack Cups}, and $42.7\%/41.3\%/54.7\%$ for \emph{Pick Any Fruits}, respectively. MiDiVLA achieves the highest success rate on all four tasks, reaching an average of $61.7\%$, compared with $38.7\%$ for LAPA and $49.3\%$ for UniVLA. This corresponds to absolute gains of $23.0$ and $12.4$ percentage points over LAPA and UniVLA, respectively.

The improvement is most pronounced on \emph{Put Carrot on Plate} and \emph{Knock Down Boxes}, where MiDiVLA exceeds LAPA by $28.0$ percentage points on both tasks. \emph{Stack Cups} remains the most challenging task and retains the lowest absolute success rate, indicating that the precision required for contact-rich alignment is bounded by the temporal stride of the tokenizer rather than by action--appearance entanglement. On \emph{Pick Any Fruits}, MiDiVLA reaches $54.7\%$; residual failures are dominated by selecting an invalid target, which depends on the semantic grounding of the backbone rather than on the latent action space. The corresponding average partial-credit scores are $10.7$, $13.5$, and $16.1$ for LAPA, UniVLA, and MiDiVLA, i.e., relative improvements of $50.5\%$ and $19.3\%$. The consistent ranking under both metrics suggests that MiDiVLA provides more reliable execution across the evaluated real-world manipulation tasks.

\subsection{Ablation Study}
\label{sec:ablation}

We conduct four controlled ablations to isolate the effects of the scale hierarchy, auxiliary objectives, VLA token selection, and pretraining data volume. Unless stated otherwise, all experiments use SSv2 for pretraining because it offers a lower computational cost. This evaluation addresses Q3. 

\begin{table}[t]
\centering
\caption{Ablation of multi-scale quantization configurations in the dynamics model.}
\label{tab:layers}
\resizebox{\columnwidth}{!}{
\begin{tabular}{l c c c c c c c}
\toprule
\multirow{2}{*}{\textbf{Scales}}
& \multicolumn{2}{c}{\textbf{Token Counts}}
& \multicolumn{5}{c}{\textbf{Tasks}} \\
\cmidrule(lr){2-3} \cmidrule(lr){4-8}
& \textbf{Action} & \textbf{Pixel}
& \textbf{G2Y} & \textbf{C2P} & \textbf{S2T} & \textbf{E2B} & \textbf{Avg} \\
\midrule
LAPA~\cite{ye2024latent} & -- & -- & 50.0 & 50.0 & 50.0 & 58.3 & 52.1 \\
\midrule
\multicolumn{8}{l}{\emph{Effect of hierarchy depth}} \\
$\{3\}$          & 9 & 0 & 37.5 & \textbf{45.8} & 58.3 & 58.3 & 50.0 \\
$\{3,4\}$        & 9  & 16 & 50.0 & \textbf{45.8} & 70.8 & \textbf{66.7} & 58.3 \\
$\{3,4,5\}$      & 9  & 41 & \textbf{62.5} & 41.7 & \textbf{75.0} & 62.5 & \textbf{60.4} \\
$\{3,4,5,6\}$    & 9  & 77 & 50.0 & 41.7 & 66.7 & 62.5 & 55.2 \\
\midrule
\multicolumn{8}{l}{\emph{Effect of scale placement}} \\
$\{1,2,3\}$      & 1 & 13 & 45.8 & 50.0 & 58.3 & 58.3 & 53.1 \\
$\{2,3,4\}$      & 4 & 25 & 41.7 & \textbf{58.3} & 50.0 & \textbf{66.7} & 54.2 \\
$\{3,4,5\}$      & 9  & 41 & \textbf{62.5} & 41.7 & \textbf{75.0} & 62.5 & \textbf{60.4} \\
$\{4,5,6\}$      & 16  & 61 & 37.5 & 41.7 & 62.5 & 54.2 & 49.0 \\
\bottomrule
\end{tabular}%
}
\par\vspace{4pt}
\begin{minipage}{\columnwidth}
\footnotesize
The upper and lower blocks vary the number and the spatial resolution of the quantization scales, respectively. Best results within each block are in \textbf{bold}. G2Y, C2P, S2T, and E2B denote Stack Green-to-Yellow, Carrot-to-Plate, Spoon-to-Towel, and Eggplant-to-Basket, respectively.
\end{minipage}
\end{table}

\begin{table}[t]
\centering
\caption{Ablations on auxiliary branches.}
\label{tab:branch_ablation}
\resizebox{\columnwidth}{!}{
\begin{tabular}{c c c c c c c}
\toprule
\multicolumn{2}{c}{\textbf{Auxiliary Branches}}
& \multicolumn{5}{c}{\textbf{Tasks}} \\
\cmidrule(lr){1-2} \cmidrule(lr){3-7}
\textbf{Degen.}
& \textbf{Comp.}
& \textbf{G2Y}
& \textbf{C2P}
& \textbf{S2T}
& \textbf{E2B}
& \textbf{Avg} \\
\midrule
\xmark & \xmark & 41.7 & \textbf{45.8} & 54.1 & \textbf{62.5} & 51.0 \\
\cmark & \xmark & \textbf{62.5} & \textbf{45.8} & 70.8 & 50.0 & 57.3 \\
\xmark & \cmark & 50.0 & 37.5 & 45.8 & 58.3 & 47.9 \\
\cmark & \cmark & \textbf{62.5} & 41.7 & \textbf{75.0} & \textbf{62.5} & \textbf{60.4}  \\
\bottomrule
\end{tabular}%
}
\par\vspace{4pt}
\begin{minipage}{\columnwidth}
\footnotesize
The degeneration and temporal composition branches respectively regularize the action bottleneck and encourage temporally compositional transition representations. Best results are in \textbf{bold}.
\end{minipage}
\end{table}

\begin{figure}[t] 
  \centering 
  \includegraphics[width=1\linewidth]{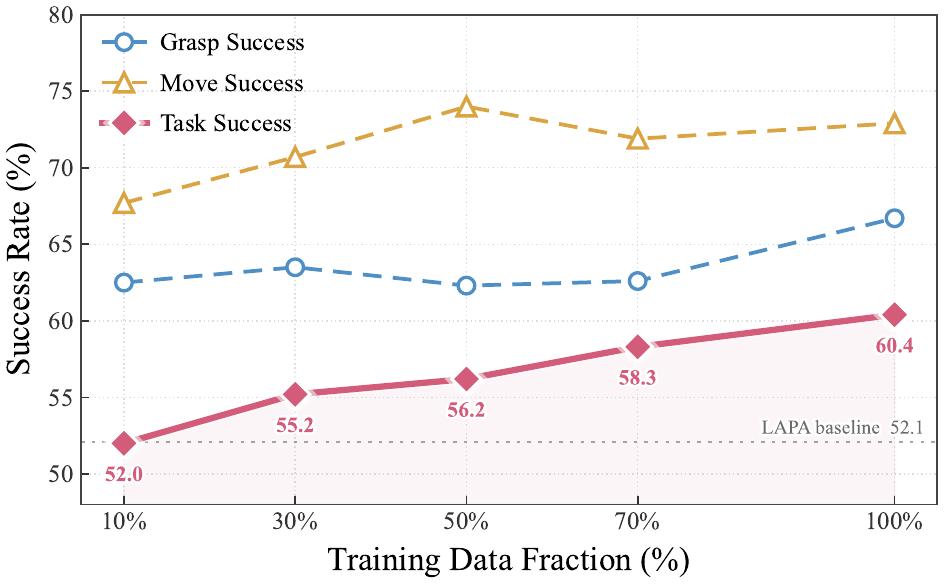} 
\caption{\textbf{Scaling behavior of MiDiVLA across training-data fractions ($10\%$--$100\%$).} Evaluated on Grasp Success, Move Success, and Task Success.
MiDiVLA matches the LAPA baseline ($52.1\%$) with $10\%$ data.}
\label{fig:scaling_law}
  % \label{fig:fintune} 
\end{figure}

\begin{table}[t]
\centering
\caption{Ablations on VLA token selection.}
\label{tab:vla_token_selection}
\resizebox{\columnwidth}{!}{
\begin{tabular}{l c c c c}
\toprule
\multirow{2}{*}{\textbf{Task}}
& \textbf{Coarsest}
& \textbf{Middle}
& \textbf{Finest}
& \textbf{All} \\
& \textbf{Scale}
& \textbf{Scale}
& \textbf{Scale}
& \textbf{Scales} \\
\midrule
Stack G2Y       & \textbf{62.5} & 41.7 & 50.0 & \textbf{62.5} \\
Carrot2Plate    & 41.7 & 37.5 & \textbf{45.8} & \textbf{45.8} \\
Spoon2Towel     & \textbf{75.0} & 45.8 & 41.7 & 62.5 \\
Eggplant2Bask   & \textbf{62.5} & 58.3 & 45.8 & 45.8 \\
\midrule
Avg             & \textbf{60.4} & 45.8 & 45.8 & 54.2 \\
\bottomrule
\end{tabular}%
}
\par\vspace{4pt}
\begin{minipage}{\columnwidth}
\footnotesize
The auxiliary branches are fixed on the first-scale bottleneck during dynamics-model training; only the latent tokens used as VLA supervision vary. Best results in each row are in \textbf{bold}.
\end{minipage}
\end{table}

\noindent\textbf{Scale configuration.}
Table~\ref{tab:layers} studies both hierarchy depth and the resolution of the coarsest grid. A single $3\times3$ scale achieves an average success rate of 50.0\%, which is below the LAPA result of 52.1\%. Adding a $4\times4$ refinement scale raises the average to 58.3\%. Extending the hierarchy with a $5\times5$ scale further improves performance to 60.4\%. A fourth scale increases the token capacity but lowers the average to 55.2\%. These results show that finer scales are useful for absorbing appearance variation, but excessive capacity does not provide additional action information.
The coarsest-grid resolution is also important. The three-scale hierarchy with grids $3\times3$, $4\times4$, and $5\times5$ reaches 60.4\%. Shifting the entire hierarchy to grids $4\times4$, $5\times5$, and $6\times6$ reduces the average to 49.0\%. At the other extreme, beginning with a single coarse token yields 53.1\%. The nine-token first scale therefore provides the strongest balance between compression and action capacity among the tested configurations. The comparison also shows that the bottleneck resolution and the multi-scale decomposition contribute complementary benefits.

\noindent\textbf{Auxiliary branch contributions.}
Table~\ref{tab:branch_ablation} isolates the degeneration and temporal composition branches. The multi-scale baseline without either branch reaches 51.0\%. Adding the degeneration branch alone improves the average to 57.3\%, showing the benefit of concentrating transition information in the first-scale bottleneck. The composition branch alone reaches 47.9\%, which is below the unconstrained baseline.

Enabling both branches produces the best result of 60.4\%, an improvement of 9.4 percentage points over the unconstrained model. This interaction indicates that temporal composition is most effective after the degeneration objective has established a cleaner action bottleneck. The degeneration branch promotes transition sensitivity, while the composition branch encourages the retained representation to remain useful across adjacent transitions.

\noindent\textbf{VLA token selection.}
Table~\ref{tab:vla_token_selection} compares the latent scales used as supervision during VLA pretraining. The dynamics model and both auxiliary branches remain fixed in this experiment. Using only the coarsest tokens achieves the highest average success rate of 60.4\%. The middle and finest tokens each obtain 45.8\%, while combining all scales reaches 54.2\%. These results indicate that the later scales contain information that is useful for visual reconstruction but less suitable as action supervision.

The coarsest representation contains only nine tokens per transition, compared with 50 tokens for the full hierarchy. Selecting this scale reduces the action sequence length by 82\% while improving downstream performance. The result supports the use of the first-scale bottleneck as the sole pseudo-label source for VLA pretraining.

\noindent\textbf{Data-scaling behavior.}
Figure~\ref{fig:scaling_law} evaluates the effect of increasing the amount of SSv2 pretraining data. With only 10\% of the dataset, MiDiVLA reaches a task success rate of 52.0\%, essentially matching the LAPA baseline of 52.1\%. Task success then rises to 60.4\% when the full dataset is used. Grasp and move success fluctuate at intermediate data fractions, but both finish above their 10\% results.

The overall trend shows that the learned representation continues to benefit from additional unlabeled video. In particular, task success improves across every evaluated data fraction, with no sign of saturation at the current data scale. This behavior supports the scalability of the proposed action-appearance factorization.

\section{Conclusion}
\label{sec:conclusion}

This work shows that the location of transition information within a multi-scale latent hierarchy is not fixed, but can be shaped through the training objective. Our analysis reveals an asymmetry: constraints applied to finer scales leave an upstream route for action leakage, whereas the coarsest scale provides a compact bottleneck with no earlier channel through which such information can escape. 
Building on this observation, MiDiVLA combines first-scale degeneration with temporal composition to produce concise latent-action supervision from video without requiring robot action labels during pretraining. The improvements observed in semantic and physical probes, simulated manipulation, and real-world execution connect the quality of this representation to downstream control, while the ablations identify bottleneck placement and auxiliary-objective interaction as the main sources of the gain. 
These findings support multi-scale factorization as a direction for learning action supervision from diverse videos, but the current evidence remains limited to a fixed quantized hierarchy and a finite set of embodiments and tasks. Extending the framework to broader video distributions and more diverse robot platforms is an important direction for establishing its generality at larger scale.

\bibliographystyle{IEEEtran}
\bibliography{references}

\end{document}